\documentclass[10pt,twocolumn,letterpaper]{article}
   
\usepackage{wacv}              %
\usepackage[accsupp]{axessibility}

\usepackage[T1]{fontenc}
\usepackage[utf8]{inputenc}
\usepackage{graphicx}
\usepackage{amsmath}
\usepackage{amssymb}
\usepackage{booktabs}
\usepackage{hyphenat}
\usepackage{multirow}
\usepackage[table]{xcolor}

\usepackage{pifont}

\newcommand{\cmark}{\ding{51}}
\newcommand{\xmark}{\ding{55}}

\usepackage{mathrsfs}

\usepackage{xspace}

\usepackage[most]{tcolorbox}
\usepackage{multicol}
\usepackage{enumitem}

\usepackage{graphicx}   %

\usepackage{xr-hyper}   %
\usepackage[pagebackref,breaklinks,colorlinks]{hyperref}

\usepackage[capitalize]{cleveref}
\crefname{section}{Sec.}{Secs.}
\Crefname{section}{Section}{Sections}
\Crefname{table}{Table}{Tables}
\crefname{table}{Tab.}{Tabs.}

\def\wacvPaperID{585} %
\def\confName{WACV}
\def\confYear{2027}

\lstdefinestyle{promptlisting}{
    basicstyle=\ttfamily\small,
    columns=fullflexible,
    keepspaces=true,
    breaklines=true,
    breakatwhitespace=true,
    showstringspaces=false,
    upquote=true
}

\newtcolorbox{promptbox}{
    enhanced,
    breakable,
    colback=white,
    colframe=black!65,
    boxrule=0.4pt,
    arc=0pt,
    outer arc=0pt,
    left=1.5mm,
    right=1.5mm,
    top=1.2mm,
    bottom=1.2mm,
    before skip=0.25em,
    after skip=0.75em
}

\newtcolorbox{constraintbox}{
    enhanced,
    colback=white,
    colframe=black!65,
    boxrule=0.4pt,
    arc=0pt,
    outer arc=0pt,
    left=1.5mm,
    right=1.5mm,
    top=1mm,
    bottom=1mm,
    before skip=0.25em,
    after skip=0.75em
}

\providecommand{\pval}[1]{\ifcsname pval@#1\endcsname\csname pval@#1\endcsname\else\textbf{??}\fi}
\expandafter\def\csname pval@backbones/sgr+vim/auroc-spread-max\endcsname{0.2}
\expandafter\def\csname pval@celeb-a/backbones/vim/auroc-spread\endcsname{4.8}
\expandafter\def\csname pval@celeb-a/claude/n-constraints\endcsname{2}
\expandafter\def\csname pval@celeb-a/convergence/final/test-auroc\endcsname{99.82}
\expandafter\def\csname pval@celeb-a/corrupt-llm/boxjitter-0.2/relations-only/auroc\endcsname{96.3}
\expandafter\def\csname pval@celeb-a/corrupt-llm/drop-0.5/relations-only/auroc\endcsname{61.8}
\expandafter\def\csname pval@celeb-a/corrupt-llm/drop-0/relations-only/auroc\endcsname{98.1}
\expandafter\def\csname pval@celeb-a/corrupt-llm/relabel-0.5/relations-only/auroc\endcsname{62.5}
\expandafter\def\csname pval@celeb-a/fooling/motif-pct-floor\endcsname{99}
\expandafter\def\csname pval@celeb-a/kb-llm/n-constraints\endcsname{12}
\expandafter\def\csname pval@celeb-a/llm/sgr+vim-w/auroc\endcsname{99.98}
\expandafter\def\csname pval@celeb-a/llm/sgr+vim-w/fpr95\endcsname{0.02}
\expandafter\def\csname pval@celeb-a/llm/sgr/auroc\endcsname{99.82}
\expandafter\def\csname pval@celeb-a/llm/sgr/fpr95\endcsname{0.15}
\expandafter\def\csname pval@coco/kb-llm/n-constraints\endcsname{9}
\expandafter\def\csname pval@coco/kb-llm/n-relational\endcsname{2}
\expandafter\def\csname pval@coco/sgr+vim-w/auroc\endcsname{91.47}
\expandafter\def\csname pval@coco/sgr+vim-w/fpr95\endcsname{33.54}
\expandafter\def\csname pval@coco/sgr/auroc\endcsname{86.67}
\expandafter\def\csname pval@coco/sgr/fpr95\endcsname{50.32}
\expandafter\def\csname pval@coco/vim/auroc\endcsname{91.00}
\expandafter\def\csname pval@coco/vim/fpr95\endcsname{37.92}
\expandafter\def\csname pval@convergence/pareto/n-after-50\endcsname{5}
\expandafter\def\csname pval@convergence/pareto/n-last-gen\endcsname{3}
\expandafter\def\csname pval@convergence/pareto/n-total\endcsname{13}
\expandafter\def\csname pval@cub200/claude/n-constraints\endcsname{1}
\expandafter\def\csname pval@cub200/convergence/err-reduction-pct\endcsname{20}
\expandafter\def\csname pval@cub200/corrupt-llm/boxjitter-0.2/relations-only/auroc\endcsname{92.0}
\expandafter\def\csname pval@cub200/corrupt-llm/drop-0.5/relations-only/auroc\endcsname{67.7}
\expandafter\def\csname pval@cub200/corrupt-llm/drop-0/relations-only/auroc\endcsname{98.4}
\expandafter\def\csname pval@cub200/corrupt-llm/relabel-0.5/relations-only/auroc\endcsname{65.9}
\expandafter\def\csname pval@cub200/kb-llm/n-constraints\endcsname{7}
\expandafter\def\csname pval@cub200/llm/sgr+mcm/gain\endcsname{27.99}
\expandafter\def\csname pval@cub200/llm/sgr/auroc\endcsname{99.14}
\expandafter\def\csname pval@cub200/llm/sgr/fpr95\endcsname{3.86}
\expandafter\def\csname pval@rival10/claude/n-constraints\endcsname{3}
\expandafter\def\csname pval@rival10/claude/sgr/auroc\endcsname{95.22}
\expandafter\def\csname pval@rival10/convergence/err-reduction-pct\endcsname{21}
\expandafter\def\csname pval@rival10/convergence/settled-gen\endcsname{15}
\expandafter\def\csname pval@rival10/corrupt-llm/drop-0/relations-only/auroc\endcsname{60.0}
\expandafter\def\csname pval@rival10/kb-llm/n-constraints\endcsname{13}
\expandafter\def\csname pval@rival10/llm/sgr+vim-w/auroc\endcsname{98.40}
\expandafter\def\csname pval@rival10/llm/sgr+vim-w/fpr95\endcsname{7.12}
\expandafter\def\csname pval@rival10/llm/sgr/auroc\endcsname{91.48}
\expandafter\def\csname pval@rival10/llm/sgr/fpr95\endcsname{41.86}

\newcommand{\arxivnotice}{\AddToHookNext{shipout/background}{%
  \put(\dimexpr(\paperwidth-\textwidth)/2\relax,\dimexpr0.35in-\paperheight\relax){%
    \parbox[b]{\textwidth}{\centering\scriptsize Accepted version. To appear in the Proceedings of the IEEE/CVF Winter Conference on Applications of Computer Vision (WACV) 2027. \copyright\ 2027 IEEE. Personal use of this material is permitted. Permission from IEEE must be obtained for all other uses, in any current or future media, including reprinting/republishing this material for advertising or promotional purposes, creating new collective works, for resale or redistribution to servers or lists, or reuse of any copyrighted component of this work in other works.}}}}

\begin{document}
\arxivnotice
\title{Neuro-Symbolic Out-of-Distribution Detection via Scene Graph Reasoning}

\author{Konstantin Kirchheim$^{1,2}$ \qquad Krzysztof Czarnecki$^{2}$ \qquad Frank Ortmeier$^{1}$\\
$^{1}$Otto von Guericke University Magdeburg, Germany \qquad $^{2}$University of Waterloo, Canada\\
{\tt\small \{kirchhei, ortmeier\}@ovgu.de \qquad k2czarne@uwaterloo.ca}
}
\maketitle

\begin{abstract}
Out-of-distribution (OOD) detection is essential for deploying neural networks in open-world settings, yet many existing detectors operate on neural statistics and provide limited insight into why an input is considered anomalous. We propose Scene Graph Reasoning (SGR), a neuro-symbolic OOD detection framework that maps images to object-centric predicate structures, where unary predicates encode object properties, while binary predicates encode relations between objects. SGR uses a Markov Logic Network to score each image according to how well its extracted structure satisfies weighted first-order constraints. The resulting detector is interpretable and does not require task-specific training of additional concept detectors on the evaluation datasets. To construct effective knowledge bases automatically, we introduce an LLM-guided multi-objective evolutionary search that jointly optimizes detection performance and constraint complexity. Experiments on RIVAL10, CUB-200, and Celeb-A show that SGR is highly effective on structurally regular domains. Our code is publicly available.\footnote{\url{https://github.com/kkirchheim/sgr-ood}} 
\end{abstract}

\section{Introduction}
\label{sec:intro}

Machine learning models often fail when confronted with inputs that deviate from the training distribution, motivating the task of out-of-distribution (OOD) detection~\cite{lu2024recent,yang2021generalized}. 
Beyond raw performance, many applications require detectors whose decisions can be inspected and aligned with domain knowledge. Neuro-symbolic approaches address this by combining neural perception with symbolic constraints over semantic concepts extracted from observations~\cite{kirchheim2024out,kirchheim2025improving}, enabling interpretable reasoning about whether an observation is compatible with the training distribution.
Such constraints can be independently verified by domain experts, supporting accountability in regulated, safety-critical, or high-stakes settings~\cite{shahrzad2022evolving}.
However, existing neuro-symbolic OOD methods exhibit several limitations. 
First, they typically represent the entire image as a single abstract entity, restricting reasoning largely to unary predicates, although individually ordinary objects may form anomalous arrangements. 
Second, many approaches require additional supervised concept detectors, increasing annotation and training cost. 
Third, constructing suitable constraint sets often relies on manual design. 
The only prior automated constraint-discovery approach for neuro-symbolic OOD
detection~\cite{kirchheim2025improving} performs sequential optimization of a single objective, which scales poorly in large hypothesis spaces and cannot capture multi-objective trade-offs.

\begin{figure*} \includegraphics[width=\textwidth]{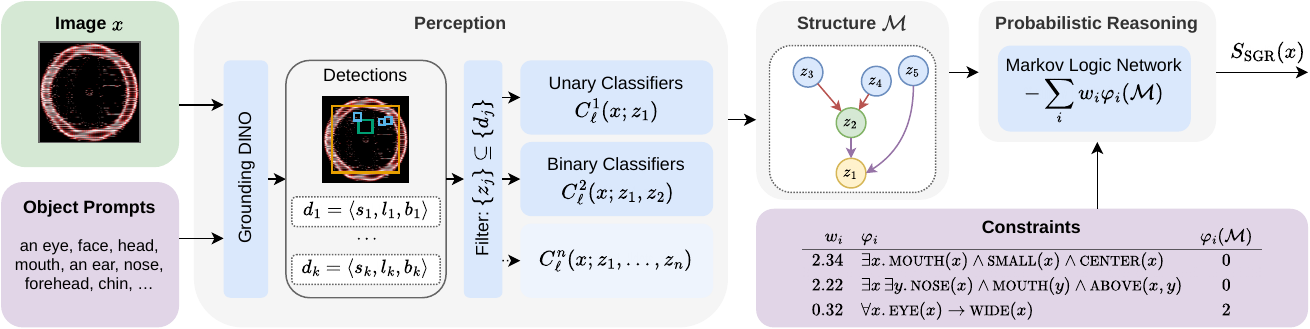} \caption{Proposed OOD detection framework. For some input image $x$, we use a text-conditioned open-set object detection model, specifically Grounding DINO, to extract a set of objects. After additional filtering, we pass the remaining detections through a set of $n$-ary classifiers $C$ to determine various attributes of and relations among objects, yielding $\mathcal{M}$, a structured representation of the scene. We then use an MLN to assign a constraint-conditioned outlier score to this representation.
} 
\label{fig:framework-overview} 
\end{figure*}

\paragraph{OOD Detection via Scene Graph Reasoning.}
In this work, we introduce Scene Graph Reasoning (SGR), an OOD detection framework that generalizes neuro-symbolic OOD detection from single-object attribute modeling to probabilistic reasoning over structured object-centric scene representations. 
An overview is provided in \cref{fig:framework-overview}.
We use Grounding DINO~\cite{liu2024grounding}, an open-vocabulary detector, to map each image to a logical structure whose predicates describe the detected objects’ attributes and relations.
When restricted to unary and binary predicates, this representation is isomorphic to a scene graph.

OOD detection can then be performed by scoring the plausibility of this structure under weighted first-order logic (FOL) constraints with a Markov Logic Network (MLN)~\cite{richardson2006markov}.
The detector is used only as a fixed, pretrained perception interface: we neither fine-tune it nor train additional concept classifiers on the evaluation datasets. 

Empirically, SGR provides a strong standalone OOD signal particularly on
\emph{structurally regular} domains, by which we mean domains with recurring
objects, attributes, or relations that can be reliably recovered by the
perception model. On our three main benchmarks, SGR captures information beyond
simple object and relation statistics and complementary to ViM. On more heterogeneous scenes, however, the lightweight
predicate representation can provide little additional signal, as demonstrated
by our additional COCO experiment.

\paragraph{Scalable Constraint Discovery.}

In \cref{sec:constraint-search}, we address the challenge of identifying suitable logical constraints for SGR. 
We introduce an LLM-guided multi-objective evolutionary search that automatically discovers effective knowledge bases from data. 
This enables SGR to scale to predicate spaces where manual rule design becomes infeasible.

\section{Background \& Related Work}

\subsection{OOD Detection}
\label{sec:background-ood}

Let $f: \mathcal{X} \rightarrow \mathbb{R}^N$ be a classifier that maps points from its input space $\mathcal{X} \subseteq \mathbb{R}^K$, drawn according to a distribution $p_{\text{data}}$, to a vector of class logits. 
An OOD detector for $f$ is a scoring function $S: \mathcal{X} \rightarrow \mathbb{R}$ that maps inputs to scalar outlier scores, such that OOD inputs, which have a low probability under $p_{\text{data}}$, receive a higher score than ID data points that have a high probability under $p_{\text{data}}$.
The final decision can then be made by a simple thresholding scheme:
\begin{equation}
    \text{outlier}(x) = \begin{cases}
        \texttt{true} & \text{if} \quad S(x) \geq \tau  \\
        \texttt{false} & \text{else} 
    \end{cases} \ . 
    \label{eq:outlier-thresholding}
\end{equation}
In practice, $\tau$ is selected on validation data according to the desired operating point, e.g., a target true-positive or false-positive rate.

Existing OOD detectors operate on signals including output probabilities and
logits~\cite{hendrycks2019scaling,liu2020energy},
latent representations~\cite{wang2022vim,lee2018simple,zhang2022out},
and gradients~\cite{lee2020gradients}; recent surveys provide broader
overviews~\cite{lu2024recent,yang2021generalized}.

\subsection{Neuro-Symbolic OOD Detection}
OOD detectors based on neural representations are broadly applicable and often strong, but they are largely black-box and cannot easily incorporate domain-specific notions of normality. 
Neuro-symbolic approaches address this, usually by combining neural perception with symbolic reasoning, allowing structured domain knowledge to guide the decision process~\cite{garcez2023neurosymbolic,besold2021neural,sarker2021neuro}.

Kirchheim \emph{et al.}~\cite{kirchheim2024out}, for example, map images to human-understandable attributes such as shape and color using DNN concept detectors. 
This allows expressing constraints over these attributes, such as \emph{``Each stop sign is red and octagonal''}:
\begin{equation}
    \forall x.\; \textsc{stop}(x) \rightarrow \textsc{red}(x) \land \textsc{octagon}(x).
\end{equation}
The attributes are determined by learned concept detectors, and the constraints are used to assess whether an observation is ID or OOD. 
Because strict logical rejection is often too rigid, Kirchheim \emph{et al.}~\cite{kirchheim2025improving} propose MLN-OOD, which uses MLNs to let constraint violations modify the outlier score probabilistically.

However, these methods treat each image as a single abstract object with a set of attributes. 
As a result, they cannot naturally express constraints over multiple objects or their relations. 
Moreover, the required concept detectors introduce additional training and inference cost and may require additional labeled data for training.

\paragraph{Scene Graph Anomaly Detection.}
Relations between multiple objects have been modeled for anomaly detection using scene graphs.
Garg \emph{et al.}~\cite{garg2021unconditional} learn a generative model of scene graphs and detect anomalous graphs by their negative log-likelihood, while Lai \emph{et al.}~\cite{lai2025scene} rank anomalous relationship triples by their rarity across observations of the same scene. In contrast, SGR performs image-level OOD detection using interpretable weighted first-order logic constraints over extracted object-centric structures.

\section{OOD Detection via Scene Graph Reasoning}
\label{sec:scene-graph-reasoning}

On a semantic level, images can be understood as collections of objects with properties that are related to one or possibly multiple objects in the scene. 
Such a setup can be represented as a structure 
\begin{equation}
    \mathcal{M} = \Big\langle D, \big(P^1\big)_{P^1 \in \mathscr{P}^{1}}, \big(P^{2}\big)_{P^2\in\mathscr{P}^{2}}, ... \Big\rangle 
\end{equation}
which consists of a domain $D = \{z_j\}$, and $n$-ary predicates $P^{n} \subseteq D^n$, the tuples of $n$ objects between which a certain relation holds. 
This representation provides a human-interpretable abstraction of the scene: 
objects correspond to elements of $D$, while unary and higher-arity predicates encode their attributes and relations. 
The structure $\mathcal{M}$ thus acts as a semantic bottleneck that compresses the image into a relational representation over detected objects, biasing OOD detection toward violations of structural consistency. 

In this work, we restrict attention to simple predicates that can be computed without additional supervised training (e.g., label-derived unary predicates and geometry-based binary relations). The framework itself supports higher-arity and learned relational predicates, which we do not instantiate in the present experiments.

To specify what constitutes a normal scene, we can use a set of constraints $\varphi=\{\varphi_i\}$ expressed in first-order
logic over the available predicates and quantified over the domain.
An example of such a constraint would be 
\begin{equation}
    \forall z_1 \exists z_2. \quad P_1(z_1) \to P_2(z_1, z_2)
\end{equation}
which states that each object in $D$ with property $P_1$ is related to some (possibly different) object in the scene by $ P_2$. 

When restricted to unary and binary predicates, such structures are isomorphic to scene graphs~\cite{zhu2022scene} (a proof is provided in the supplementary material), and consequently, the constraints can be interpreted as constraints on the structure of a scene graph. 
We therefore refer to our approach as \emph{Scene Graph Reasoning} (SGR). 

To assess if a particular input complies with these constraints, we could check if the structure $\mathcal{M}$ satisfies all formulas in a knowledge base $\varphi$, written $\mathcal{M} \models \varphi$. 
However, due to perception noise, a strict check might be too inflexible for practical vision applications. Therefore, in practice, a probabilistic relaxation of this satisfaction is employed, so that instead of requiring strict compliance, we assess the plausibility of the scene with respect to the constraints probabilistically. 

In the following, we describe how such a structure can be obtained from the scene by using a prompt-conditioned open-vocabulary object detector model and a set of classifiers (\cref{sec:scene-graph-extraction}). 
We then explain how probabilistic constraint-based reasoning can be used to assign outlier scores to input images (\cref{sec:constraint-checking}).  
Finally, we describe how our method can be combined with existing neural OOD detectors that operate on latent representations (\cref{sec:combination}).

\subsection{Computing the Structure}
\label{sec:scene-graph-extraction}
As a first step, we extract a set of relevant objects $D$ from some input image $x$. 
To this end, we adopt Grounding DINO~\cite{liu2024grounding}, a prompt-conditioned open-vocabulary vision-language model that detects object instances based on a set of user-defined prompts, each consisting of a set of tokens. 
Given an input image and a list of object prompts, this yields a set of detections $d_j=\langle s_j, l_j, b_j \rangle$ where $s_j \in [0,1]$ is a score, $l_j$ is a label, and $b_j \in \mathbb{R}^4$ is a bounding box. 

\subsubsection{Determining the Domain}
To obtain the elements of the domain, we apply a set of filters to the detections. We discard any detection whose label does not match the original object prompts provided to Grounding DINO. 
Furthermore, we suppress redundant detections by removing objects with identical textual labels whose bounding boxes exhibit high spatial overlap, as measured by Intersection over Union (IoU). 
Finally, we retain at most \(\kappa \in \mathbb{N}\) objects by selecting those with the highest confidence scores $s_j$. The remaining detections $z_j$ constitute our domain $D$.

\subsubsection{Determining Predicates}
Afterwards, we determine the predicates that hold for different combinations of objects. 
For each $n$-ary predicate, $P_\ell^n \in \mathscr{P}^n$, we define a binary classifier $C_\ell^n: \mathcal{X} \times D^n \rightarrow \{ 0, 1 \}$ that takes the input image and a tuple of $n$ detections to determine if the corresponding predicate holds for these objects. 
Each $n$-ary classifier is evaluated over all possible combinations of $n$ objects. 
Limiting the domain size to $\kappa$ keeps this enumeration tractable in practice.

Predicate classifiers may use the image, label, score, and bounding box of each detection. 
In our experiments, unary predicates are derived from labels and bounding-box attributes, while binary predicates are computed from relative bounding-box geometry. 
More complex predicates, such as \textsc{sitsOn}$(a,b)$, indicating that $a$ is sitting on $b$, could be instantiated with learned classifiers. 

\subsection{Probabilistic Constraint Checking}
\label{sec:constraint-checking}

Rather than enforcing constraints as hard logical requirements, which would be overly rigid in the presence of noise or occlusions, we adopt a probabilistic relaxation using MLNs~\cite{richardson2006markov}. 
For a domain $D$, an MLN defines a probability distribution over possible structures conditioned on a set of weighted first-order constraints:
\begin{equation}
    \mathbb{P}(\mathcal{M}) = \frac{1}{Z} \exp\!\bigl( -E(\mathcal{M}) \bigr),
    \label{eq:mln}
\end{equation}
where $E(\mathcal{M}) = -\sum_i w_i \varphi_i(\mathcal{M})$ is the energy of the structure, $Z$ is the normalizing partition function, $w_i \in \mathbb{R}$ is the weight of constraint $\varphi_i$, and $\varphi_i(\mathcal{M})$ denotes the number of satisfied groundings of that constraint in the structure $\mathcal{M}$.

The partition function $Z = \sum_{\mathcal{M}'} \exp(-E(\mathcal{M}'))$ sums over all possible structures on $D$.
Since our constraints do not refer to particular objects, $Z$ depends on $D$ only through its size $|D|$.
The MLN thus defines a distribution over structures conditioned on the number of detected objects, which may vary between images.
A discussion of domain-size normalization is provided in the supplementary material.

\paragraph{Weight Learning.}
The weights can be learned by maximizing the pseudo-likelihood~\cite{besag1975statistical} on ID training structures~\cite{richardson2006markov}.
A positive weight indicates that additional satisfied groundings lower the energy of a structure, i.e., make it more compatible with the ID distribution, whereas a negative weight indicates the opposite.
Consequently, a structure may receive a higher energy either because positively weighted constraints are satisfied less often or negatively weighted ones more often than on ID data.

\paragraph{Outlier Score.}
For an image $x \in \mathcal{X}$ with extracted structure $\mathcal{M}=\phi(x)$, we could in principle use the negative log-likelihood $-\log\mathbb{P}(\phi(x))$ as an outlier score.
However, computing the MLN partition function $Z$ is generally intractable. 
We therefore use the MLN energy, which omits $\log Z$:
\begin{equation}
S_{\text{SGR}}(x) = E(\phi(x)) = - \sum_i w_i\,\varphi_i(\phi(x)) .
\label{eq:sgr-score}
\end{equation}
For a fixed domain size, the energy ranks structures exactly like the negative log-likelihood, and higher energy corresponds to lower compatibility with the learned constraint model.
The final decision follows the thresholding scheme in \cref{eq:outlier-thresholding}.

Because this score uses unnormalized grounding counts, it is not invariant to
domain size. We retain this formulation because object count may itself carry
OOD information; normalizing the counts by the number of possible groundings
does not improve performance and substantially degrades it on RIVAL10 (see supplementary material).

\subsection{Score Fusion}
\label{sec:combination}

Since SGR scores images through an abstract symbolic representation rather than directly through pixels or classifier features, it can be less sensitive to appearance-level shifts such as texture or style, as long as the open-vocabulary detector extracts a stable structure. 
Depending on the application, this property can be beneficial, but may also cause SGR to miss distribution shifts that leave the detected objects, attributes, or relations intact.

Neural OOD detectors are sensitive to such appearance-level discrepancies and can therefore complement SGR. 
To combine both signals, we first normalize the SGR score and an auxiliary detector score $S_f$ using min-max statistics of the ID training data:
\begin{equation}
\hat{S}(x)
=
\mathrm{clip}\left(
\frac{S(x)-S_{\min}}
{S_{\max}-S_{\min}},
0,1
\right),
\end{equation}
where $S_{\min}$ and $S_{\max}$ are the minimum and maximum ID scores for the corresponding detector. %
This maps scores to $[0,1]$, preserving their ordering within the fitted range, while values outside this range are clipped. 
Thus, larger normalized values indicate stronger OOD evidence up to saturation.
We then combine the normalized scores additively, with a weight $\alpha \in [0, 1]$ selected on a \emph{tuning set} that combines the ID training data with held-out OOD samples (\cref{sec:evolutionary-optimization}):
\begin{equation}
S_{\text{combined}}(x) = \alpha\, \hat{S}_{\text{SGR}}(x) + (1-\alpha)\, \hat{S}_f(x). 
\end{equation}
A comparison of different fusion variants is provided in the supplementary material.

The effectiveness of SGR depends on selecting a suitable constraint knowledge base over the predicate space. However, manual rule design may become impractical as predicate sets grow. 

\section{Evolutionary Constraint Search}
\label{sec:constraint-search}

\begin{figure*}
    \centering
    \includegraphics[width=.85\linewidth]{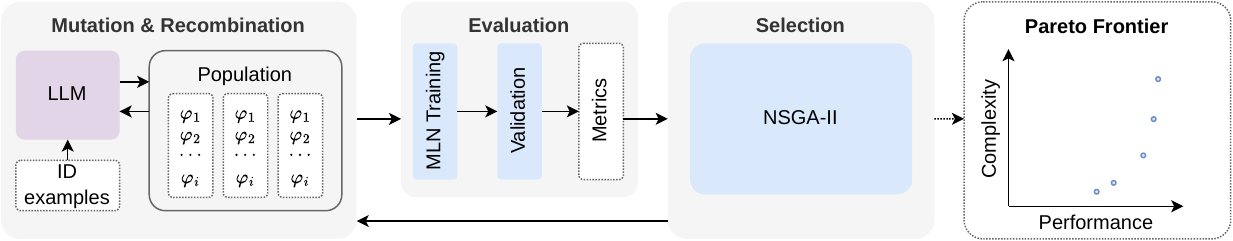}
    \caption{
    Proposed evolutionary algorithm for knowledge-base optimization. Each candidate knowledge base is evaluated by training the corresponding MLN and computing performance and complexity. 
    The best constraints are selected by NSGA-II~\cite{deb2002fast}. 
    LLMs iteratively refine the population by sampling new constraints conditioned on existing rules and ID examples, yielding knowledge bases with different performance--complexity trade-offs.
    }
    \label{fig:evo-opti}
\end{figure*}

Prior work by Kirchheim \emph{et al.}~\cite{kirchheim2025improving} proposed, to the best of our knowledge, the only existing algorithm for constraint discovery in the context of OOD detection. 
However, their sequential optimization strategy scales linearly with the number of possible constraints and becomes impractical for large predicate sets.
To scale SGR beyond small predicate sets, we introduce a multi-objective evolutionary search that fits and refines knowledge bases from data.
An overview of the optimization pipeline is shown in~\cref{fig:evo-opti}. 

\subsection{Optimization Objectives}
\label{sec:training-objectives}

We optimize knowledge bases for two objectives: detection performance and complexity. 
Performance is measured by the validation AUROC between the ID and OOD samples of the tuning set, while complexity is measured by the number of constraints $|\varphi|$. 
This favors compact knowledge bases and discourages redundant or semantically inert constraints.

\subsection{Constraint Sampling}
\label{sec:sampling-constraints}
Since uniform sampling from a large space of possible constraints might be inefficient, we use an LLM as a proposal mechanism for candidate constraints. 
Each prompt specifies the available predicates, the available logical operators, the quantifiers, and syntactic rules for valid formulas. 
Furthermore, the prompt may also include the current knowledge base, as well as a number of examples of ID scene graph structures, yielding a proposal distribution
\begin{equation}
\varphi_{m+1} \sim p_{\text{LLM}}\big(\{\varphi_i\}_{i=1}^{m}, \{\mathcal{M}_t\}_{t=1}^{T}\big),
\end{equation}
where the conditioning sets may be empty.
In practice, sampling a batch of constraints per query can be more efficient.

\subsection{Genetic Operators}
\label{sec:genetic-operators}

Given a population of knowledge bases, the evolutionary algorithm refines the population over successive generations by applying standard genetic operators: mutation, recombination, and selection.

\paragraph{Mutation.}

Each newly generated individual is subject to mutation with a fixed probability. We implement two simple yet effective mutation strategies:  
(1) appending a newly sampled constraint, obtained via the LLM sampling process described in~\cref{sec:sampling-constraints}, to the knowledge base, and  
(2) removing a randomly selected constraint.  
These operations alter the size and composition of the knowledge base, facilitating both exploration and bloat control.

\paragraph{Recombination.}

To generate offspring from two parent knowledge bases, we perform uniform crossover: each constraint from both parents is selected independently with 50\% probability, while ensuring that the resulting constraint set contains no duplicates. 
This encourages the propagation of useful constraints while maintaining population diversity.

\paragraph{Selection.}

For each knowledge base, we train the associated MLN parameters on ID scene graph structures using pseudo-likelihood maximization. We then evaluate performance on the tuning set, yielding scalar metrics for each objective (cf.~\cref{sec:training-objectives}). Survivors are selected using the NSGA-II algorithm~\cite{deb2002fast}, which retains the non-dominated individuals on the current Pareto frontier and promotes diversity via crowding distance.

\section{Evaluation}

Our goal is to evaluate whether object-centric predicate representations provide useful information for OOD detection beyond conventional neural statistics. To isolate the effect of this abstraction, we restrict SGR to lightweight predicates that require no task-specific concept-detector training. Unary predicates are derived from open-vocabulary detection labels and bounding-box attributes, while binary predicates encode simple geometric relations.

We compare SGR against established neural OOD baselines and additionally combine it with Virtual Logit Matching (ViM)~\cite{wang2022vim}, denoted SGR+ViM, to assess whether symbolic and neural anomaly signals are complementary. Unless stated otherwise, results are averaged over the same set of OOD datasets.

\subsection{Experimental Setup}

\subsubsection{Baseline Classifier Training}
For all experiments, we use ResNet-50~\cite{he2016deep} pretrained on ImageNet~\cite{russakovsky2015imagenet} as the backbone architecture for the image classifiers $f$ for which OOD detection is performed. Input images are resized to 
$224 \times 224$ and normalized using standard ImageNet statistics. Training is performed using stochastic gradient descent with Nesterov momentum and a cosine annealing learning rate schedule~\cite{loshchilov2016sgdr}. 
All baseline OOD detectors except MCM~\cite{ming2022delving}, which uses CLIP ViT-B/16~\cite{radford2021learning}, are derived from this classifier. 

\subsubsection{Scene Graph Extraction}
Object prompts are specified per dataset and derived from publicly available class or attribute annotations, without using OOD data for their construction. 
We limit the number of detected objects per image to $\kappa=5$.
Additional ablations on fusion, domain-size normalization, and perception corruption are provided in the supplementary material.

\subsubsection{Evolutionary Optimization}
\label{sec:evolutionary-optimization}

Scene graph structures are independent of the constraint set and are therefore precomputed once for all  images. 
Since an MLN contains only a single parameter per constraint, training and evaluating it is computationally cheap. 
For training, we use at most five L-BFGS iterations~\cite{liu1989limited} with strong-Wolfe line search.
In practice, wall time is dominated by constraint sampling from the LLM, for which we use Qwen3-8B~\cite{yang2025qwen3}, served with vLLM~\cite{kwon2023efficient}.

The evolutionary search runs for 100 generations with a population of 1000 knowledge bases, each initialized with 10 constraints. 
We use a mutation and a survival rate of 0.5. 
Optimization jointly maximizes the validation AUROC on the tuning set, which consists of scene graphs extracted from the ID training images and from held-out OOD images (Textures~\cite{cimpoi2014describing}), while minimizing complexity measured by the number of constraints.
While the resulting knowledge base may depend on the chosen OOD distribution, expert knowledge bases can be obtained without dependence on OOD data.
Hyperparameters of the neural baselines are tuned against Textures on held-out ID data, and the fusion weights $\alpha$ on the tuning set.

Unless stated otherwise, reported results correspond to the Pareto-optimal knowledge base with the highest AUROC. 
Knowledge bases are optimized for standalone SGR; for SGR+ViM we reuse the same knowledge base to isolate the effect of score fusion.

\subsubsection{OOD Datasets}
We measure the performance of all detectors by computing metrics on the ID test dataset and several OOD datasets, namely Places365~\cite{zhou2017places}, NINCO~\cite{bitterwolf2023or}, iNaturalist~\cite{horn2018inaturalist}, ImageNet-O~\cite{hendrycks2019natural}, and FoolingImages~\cite{nguyen2015deep}.
We report mean performance metrics over all OOD datasets.
Textures is used only for validation and is never used as an OOD test distribution.

\begin{table*}[t]
\centering
\caption{Mean OOD detection performance across datasets. Best values are shown in \textbf{bold}, second best \underline{underlined}. All values are in percent. \emph{OOD Val.} indicates whether OOD validation data are used; \emph{KB} denotes the knowledge-base construction method. MLN-OOD~\cite{kirchheim2025improving} and Logic-OOD~\cite{kirchheim2024out} are omitted for CUB-200 because evaluation is computationally infeasible in this setting.
For Logic-OOD~\cite{kirchheim2024out}, the greedy constraint search for the fusion with ViM accepts no constraint on Celeb-A or RIVAL10, so Logic-OOD reduces to ViM and its entries are left empty.}
\label{tab:results-joint}
\setlength{\tabcolsep}{2.5pt}
\renewcommand{\arraystretch}{1.05}
\resizebox{0.72\linewidth}{!}{%
\begin{tabular}{lcc cccccc}
\hline
\multirow{2}{*}{\textbf{Method}} &
\multirow{2}{*}{\textbf{OOD Val.}} &
\multirow{2}{*}{\textbf{KB}} &
\multicolumn{2}{c}{\textbf{RIVAL10}} &
\multicolumn{2}{c}{\textbf{CUB-200}} &
\multicolumn{2}{c}{\textbf{Celeb-A}} \\
\cmidrule(lr){4-5} \cmidrule(lr){6-7} \cmidrule(lr){8-9}
& & &
AUROC $\uparrow$ & FPR95 $\downarrow$ &
AUROC $\uparrow$ & FPR95 $\downarrow$ &
AUROC $\uparrow$ & FPR95 $\downarrow$ \\
\hline
MSP~\cite{hendrycks2016baseline}
    & \xmark  & \xmark & 94.17 & 47.66 & 86.28 & 44.79 & 92.74 & 80.52 \\
EBO~\cite{liu2020energy}
    & \xmark  & \xmark & 96.77 & 13.30 & 93.41 & 29.36 & 98.57 & 4.06 \\
DICE~\cite{sun2022dice}
    & \cmark & \xmark & 96.86 & 13.97 & 94.68 & 26.63 & 99.51 & 2.66 \\
NCI~\cite{liu2025detecting}
    & \cmark & \xmark & 96.99 & 13.67 & 96.66 & 15.03 & 99.40 & 2.57 \\
Mahalanobis~\cite{lee2018simple}
    & \xmark  & \xmark & 92.76 & 25.91 & 89.29 & 38.93 & 99.82 & 0.62 \\
ViM~\cite{wang2022vim}
    & \cmark & \xmark & 98.01 & 8.06 & 97.89 & 9.15 & 99.91 & 0.38 \\
SHE~\cite{zhang2022out}
    & \xmark  & \xmark & 96.41 & 16.58 & 91.03 & 48.47 & 99.47 & 2.29 \\
KNN~\cite{sun2022out}
    & \cmark & \xmark & 95.61 & 16.35 & 72.37 & 62.89 & 97.44 & 14.05 \\
fDBD~\cite{liu2023fast}
    & \cmark & \xmark & 97.82 & 9.02 & 96.79 & 14.91 & 98.89 & 3.06 \\
GEN~\cite{liu2023gen}
    & \cmark & \xmark & 96.78 & 13.24 & 88.02 & 42.10 & 98.21 & 4.10 \\
CARef~\cite{ling2025cadref}
    & \cmark & \xmark & 97.20 & 10.69 & 97.31 & 12.64 & 98.98 & 3.95 \\
CADRef~\cite{ling2025cadref}
    & \cmark & \xmark & 97.77 & 9.36 & 97.37 & 12.76 & 98.97 & 3.68 \\
NECO~\cite{ben2024neco}
    & \cmark & \xmark & 93.35 & 22.67 & 90.52 & 37.66 & 80.33 & 47.13 \\
MCM~\cite{ming2022delving}
    & \xmark  & \xmark & 98.13 & 8.85 & 71.20 & 75.86 & 99.08 & 2.60 \\
Logic-OOD~\cite{kirchheim2024out}
    & \cmark & Greedy~\cite{kirchheim2025improving} & -- & -- & -- & -- & -- & -- \\
MLN-OOD~\cite{kirchheim2025improving}
    & \cmark & Greedy~\cite{kirchheim2025improving} & 70.52 & 84.07 & -- & -- & 72.19 & 52.14 \\
MLN-OOD+ViM~\cite{kirchheim2025improving}
    & \cmark & Greedy~\cite{kirchheim2025improving} & 98.18 & \underline{7.50} & -- & -- & \underline{99.93} & 0.24 \\
\hline
\rowcolor{gray!5} SGR (ours)
    & \cmark & Evolution+LLM & 91.48 & 41.86 & 99.14 & 3.86 & 99.82 & 0.15 \\
\rowcolor{gray!5} SGR+ViM (ours)
    & \cmark & Evolution+LLM & \textbf{98.40} & \textbf{7.12} & \textbf{99.85} & \textbf{0.55} & \textbf{99.98} & \textbf{0.02} \\
\hline
\rowcolor{gray!5} SGR (ours)
    & \xmark  & Expert & 90.67 & 42.61 & 98.68 & 9.98 & 99.52 & 0.48 \\
\rowcolor{gray!5} SGR+ViM (ours)
    & \cmark & Expert & \underline{98.32} & 7.58 & \underline{99.82} & \underline{0.64} & \textbf{99.98} & \textbf{0.02} \\
\rowcolor{gray!5} SGR (ours)
    & \cmark & Evolution+Uniform & 89.44 & 46.95 & 98.79 & 5.53 & 99.45 & 0.83 \\
\rowcolor{gray!5} SGR+ViM (ours)
    & \cmark & Evolution+Uniform & 98.03 & 9.24 & 99.80 & 1.04 & \textbf{99.98} & \underline{0.03} \\
\hline
\end{tabular}

}%
\end{table*}

\subsection{Celeb-A}

Celeb-A~\cite{liu2015deep} is a large face dataset with rich part-level structure. 
Because faces in Celeb-A exhibit high regularity, we expect this dataset to be well suited to SGR.
We split it into training and test sets with 150,000 and 50,000 images, respectively. 
For the baseline detectors, we train a classifier on the \emph{male} label. 
For Grounding DINO, we use 17 prompts to extract facial components such as \emph{face, eye, nose, mouth}, and \emph{chin}. 
From these detections, we extract unary predicates describing \emph{class, location, aspect} and \emph{size} as well as relations describing \emph{relative position} and \emph{containment}.  

The results in \cref{tab:results-joint} show that standalone SGR outperforms all baselines in terms of FPR95 (\pval{celeb-a/llm/sgr/fpr95}) while remaining competitive in AUROC (\pval{celeb-a/llm/sgr/auroc}). 
Combining SGR with ViM further improves performance, surpassing all neural and neuro-symbolic baselines.
These results support the hypothesis that SGR is especially effective in domains with pronounced structural regularities.

\subsection{CUB-200}

The CUB-200 dataset~\cite{wah2011caltech} contains images of 200 bird species with 5,994 training and 5,794 test images. 
We train a classifier on the \emph{class} label to obtain baseline OOD detectors. 
Although the dataset provides detailed attribute annotations (e.g., \emph{color} and \emph{body-part patterns}), we do not train additional classifiers for these concepts. 
Instead, we incorporate these attributes into the object prompts, conditioning Grounding DINO to detect 14 object types such as \emph{bird, beak, wing, tail, head, throat, eye}, and \emph{leg} with varying colors and patterns.

After detection filtering, we determine \emph{color} and \emph{pattern} directly from the textual labels. 
The resulting scene graphs contain unary predicates for \emph{class, color, pattern, location, aspect}, and \emph{size}, as well as binary relations describing \emph{relative position} and \emph{containment}.

As shown in \cref{tab:results-joint}, standalone SGR achieves \pval{cub200/llm/sgr/auroc} AUROC and \pval{cub200/llm/sgr/fpr95} FPR95, outperforming all standalone baselines.
Combining SGR with ViM further improves performance. %

\subsection{RIVAL10}
The RIVAL10 dataset~\cite{moayeri2022comprehensive} is a subset of the ImageNet dataset that covers the CIFAR-10 classes. 
Compared with the other datasets, RIVAL10 exhibits the least structural regularity.
The training and test sets contain 21,098 and 5,286 images, respectively. 
We train DNNs on the \emph{class} attribute to compute baseline OOD detection performance. 

During scene graph extraction, we provide Grounding DINO with 28 object prompts to detect objects of the classes present in the dataset, as well as some auxiliary concepts, such as \emph{water}, \emph{road}, and \emph{eye}. 
From these detections, we again derive unary predicates for \emph{class, location, aspect} and \emph{size}, and geometric relations for \emph{relative position} and \emph{containment}.

As shown in \cref{tab:results-joint}, standalone SGR achieves \pval{rival10/llm/sgr/auroc} AUROC and \pval{rival10/llm/sgr/fpr95} FPR95, trailing the strongest neural baselines in this less structurally regular setting.
However, combining SGR with ViM yields the best overall result, reaching \pval{rival10/llm/sgr+vim-w/auroc} AUROC and \pval{rival10/llm/sgr+vim-w/fpr95} FPR95.
This indicates that the symbolic predicate-space signal remains complementary even when shared structural regularities are comparatively weak.

\medskip 
We additionally evaluate on the heterogeneous COCO dataset~\cite{lin2014microsoft} in the supplementary
material. SGR does not outperform strong neural baselines, and optimization
retains only a few relational constraints, indicating that our current geometric
relations provide little stable signal for such scenes.

\subsection{Ablations}

\paragraph{Contribution of Components.}
We ablate the predicate representation by comparing the full model with reduced variants.
\emph{Unary only} removes all constraints containing binary predicates, whereas \emph{relational only} retains only constraints containing binary predicates.
As simple statistical baselines, \emph{object count} uses the number of detections, while \emph{object frequency} and \emph{relation frequency} score images by the empirical rarity of detected object labels and relation triples in the ID training data, respectively.

Each selected knowledge base contains two relational constraints (\cref{tab:component-ablation-nex2}). On Celeb-A and RIVAL10, removing them changes performance only slightly.
On CUB-200, they mainly suppress false positives: without them, FPR95 increases substantially.
Alone, the two CUB-200 relational constraints, which assert that an eye is inside a bird and inside a head, already form a strong detector. %
The substantially weaker count- and frequency-based baselines indicate that SGR encodes information beyond simple object statistics or empirical predicate frequency.

\begin{table}
\centering
\footnotesize
\caption{Ablation of different components of SGR.}
\label{tab:component-ablation-nex2}
\begin{tabular}{l ccc}
  \toprule
  & \multicolumn{3}{c}{AUROC$\uparrow$\,/\,FPR95$\downarrow$} \\
  \cmidrule(lr){2-4}
  Component & \textbf{Celeb-A} & \textbf{CUB-200} & \textbf{RIVAL10} \\
  \midrule
  Full SGR & \textbf{99.82}\,/\,\underline{0.15} & \textbf{99.14}\,/\,\textbf{3.86} & \textbf{91.48}\,/\,\textbf{41.86} \\
  Unary only & \underline{99.81}\,/\,\textbf{0.09} & 98.34\,/\,\underline{15.10} & \underline{91.23}\,/\,\underline{44.01} \\
  Relational only & 98.11\,/\,20.76 & \underline{98.38}\,/\,20.54 & 60.01\,/\,81.40 \\
  \midrule
  Object count & 93.49\,/\,80.00 & 93.00\,/\,64.44 & 88.23\,/\,61.33 \\
  Object freq. & 87.10\,/\,63.72 & 82.39\,/\,96.65 & 84.37\,/\,67.24 \\
  Relation freq. & 98.53\,/\,7.05 & 94.01\,/\,40.06 & 86.54\,/\,52.11 \\
  \bottomrule
\end{tabular}
\end{table}

\begin{figure*}[t]
    \centering
     \hfill
    \begin{subfigure}[t]{0.35\linewidth}
        \centering
        \includegraphics[width=\linewidth]{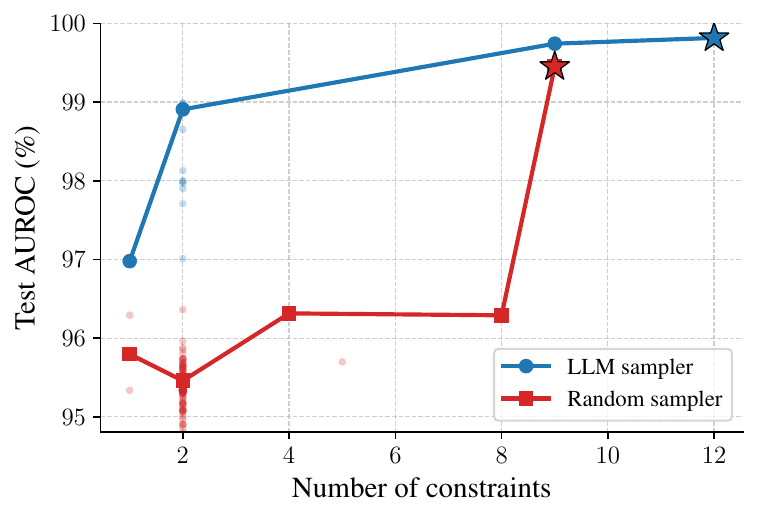}
        \caption{Celeb-A Pareto frontier.}
        \label{fig:celeb-a-pareto-frontier}
    \end{subfigure}
    \hfill
    \begin{subfigure}[t]{0.60\linewidth}
        \centering
        \includegraphics[width=\linewidth]{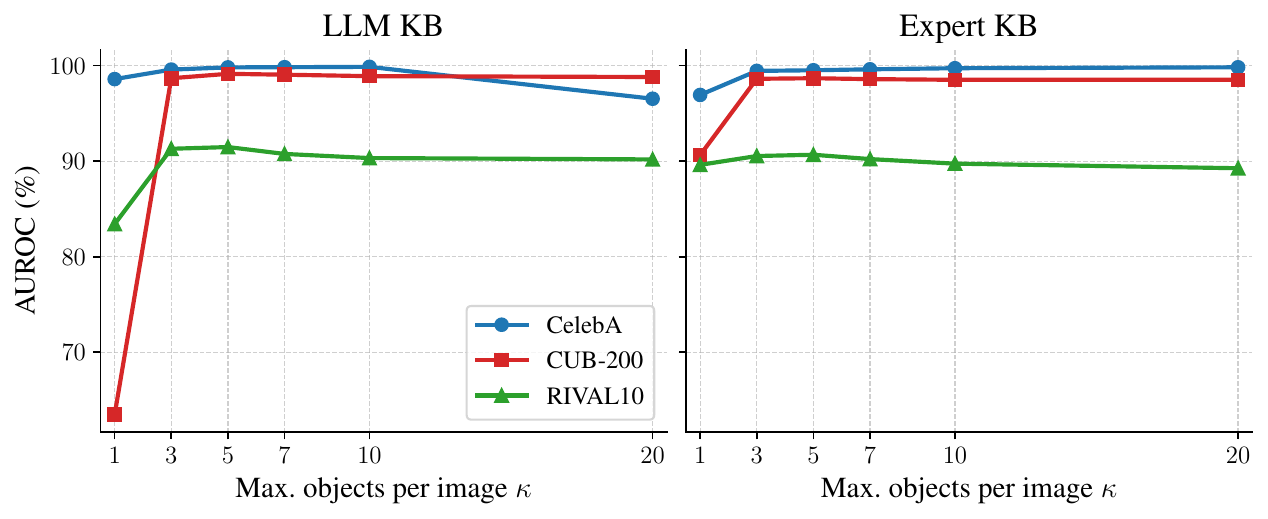}
        \caption{OOD detection performance for different values of $\kappa$.}
        \label{fig:nsweep-datasets}
    \end{subfigure}
     \hfill
    \caption{
Analysis of constraint optimization and detection sparsity. 
(a) Celeb-A knowledge bases on the validation Pareto frontier of the final population for LLM-guided and random constraint sampling, at their test AUROC; stars mark the reported knowledge bases.
(b) Effect of the detection cap $\kappa$ for LLM-optimized and expert knowledge bases. 
Performance generally saturates after a few retained detections.
}
    \label{fig:constraint-optimization-analysis}
\end{figure*}

\paragraph{Number of Detected Objects.}
\Cref{fig:nsweep-datasets} studies the maximum number of retained detections, $\kappa$. 
On Celeb-A and CUB-200, performance improves for small $\kappa$ and saturates around $\kappa\in\{3,5\}$; beyond this point, additional detections provide little benefit. 
The LLM-optimized knowledge bases depend on the domain size they were optimized for ($\kappa=5$): with a single detection, the RIVAL10 and CUB-200 ones drop sharply, and the Celeb-A one degrades at $\kappa=20$.

\paragraph{Comparison to Uniform Sampling.}

LLM-guided sampling outperforms uniform sampling for standalone SGR on all
three datasets and matches or exceeds it for SGR+ViM (\cref{tab:results-joint}).
It also tends to explore the performance--complexity Pareto
frontier more effectively (see, \eg, \cref{fig:celeb-a-pareto-frontier}).
Furthermore, the selected LLM constraints are qualitatively more semantically coherent
and interpretable; examples are provided in the supplementary material.

\paragraph{Rotated Celeb-A.}

To further isolate the contribution of geometric, relational constraints, we construct a  synthetic benchmark by rotating Celeb-A images by \(90^\circ\), \(180^\circ\), and \(270^\circ\), treating the rotated images as OOD. Unlike the standard OOD datasets, this preserves the underlying image content while selectively perturbing spatial structure.

All Celeb-A knowledge bases encode spatial relations between facial components.
As shown in \cref{tab:ablation_celeba}, relational-only reasoning substantially outperforms unary-only reasoning on these rotations for both the manually constructed and the learned knowledge base, while object count is close to chance.
For the learned knowledge base, the relational constraints alone even outperform the full model.
In contrast, unary predicates remain strong on the standard OOD datasets, showing that unary and relational predicates capture complementary signals and that spatial relations become especially useful under geometric shifts.

\begin{table}[t]
  \centering
\caption{Ablation of the system's components on Celeb-A,
  using the expert and the learned knowledge base. Mean performance over all rotations for plain SGR.
  }
  \label{tab:ablation_celeba}
  \setlength{\tabcolsep}{5pt}
  \resizebox{.9\columnwidth}{!}{%
  
\begin{tabular}{l cc cc}
    \toprule
    & \multicolumn{2}{c}{Standard OOD} & \multicolumn{2}{c}{Rotation} \\
    \cmidrule(lr){2-3}\cmidrule(lr){4-5}
    Component & AUROC\,$\uparrow$ & FPR95\,$\downarrow$
              & AUROC\,$\uparrow$ & FPR95\,$\downarrow$ \\
    \midrule
    \multicolumn{5}{l}{\emph{Expert KB}} \\
    Full & 99.52 & 0.48 & 96.09 & 12.76 \\
    Unary only & 99.61 & 1.15 & 91.48 & 33.30 \\
    Relational only & 99.12 & 1.06 & 95.42 & 12.09 \\
    \multicolumn{5}{l}{\emph{Learned KB}} \\
    Full & \textbf{99.82} & 0.15 & 98.84 & 4.54 \\
    Unary only & 99.81 & \textbf{0.09} & 89.85 & 53.32 \\
    Relational only & 98.11 & 20.76 & \textbf{98.99} & \textbf{0.95} \\
    \midrule
    Object count & 93.49 & 80.00 & 50.01 & 100.00 \\
    \bottomrule
  \end{tabular}

  }
\end{table}

\subsection{Interpretability}
\begin{figure}
    \centering
\includegraphics[width=\linewidth]{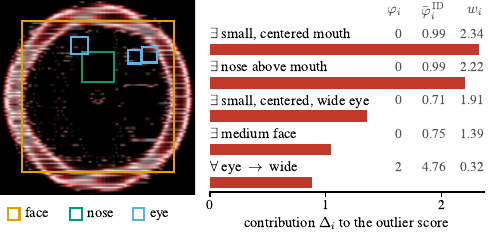}
    \caption{
Constraint-level explanation for a FoolingImages sample~\cite{nguyen2015deep} under the learned Celeb-A knowledge base.
Left: the detected face-related objects.
Right: the five largest contributions $\Delta_i$ to the SGR outlier score relative to typical ID Celeb-A faces, each listed with the sample's value $\varphi_i$ of the constraint, its ID mean $\bar{\varphi}^{\mathrm{ID}}_i$, and its weight $w_i$.
}
    \label{fig:fooling}
\end{figure}

SGR yields constraint-level explanations because \cref{eq:sgr-score} decomposes over weighted grounding counts. 
For each constraint $\varphi_i$, we compute its contribution relative to its ID mean as
\[
\Delta_i(x)=-w_i\bigl(\varphi_i(\phi(x))-\bar{\varphi}^{\mathrm{ID}}_i\bigr),
\]
where $\bar{\varphi}^{\mathrm{ID}}_i$ denotes the mean of $\varphi_i$ on ID data.
For an existential constraint, $\varphi_i \in \{0,1\}$ and $\bar{\varphi}^{\mathrm{ID}}_i$ is the fraction of ID samples that satisfy it; for a universal constraint, $\varphi_i$ counts the detected objects that satisfy it.
Positive values of $\Delta_i$ indicate fewer satisfied groundings of a positively weighted constraint, or more of a negatively weighted one, than on ID data, and increase the outlier score. 
For example, the image in \cref{fig:fooling} contains a face, a nose, and three eyes but no mouth, so it lacks both a small, centered mouth and a nose above a mouth, two constraints satisfied by more than \pval{celeb-a/fooling/motif-pct-floor}\% of ID faces.
In addition, the face is not medium-sized, no eye is small, centered, and wide, and all three eyes violate the universal rule that eyes are wide.
Together, this explains the rejection through violated constraints rather than neural feature statistics.
However, the model used to obtain the structure itself remains opaque. 

\section{Conclusion}
We presented Scene Graph Reasoning, a neuro-symbolic OOD detector based
on weighted logical constraints over object-centric predicate structures.
SGR performs particularly well on structurally regular domains, where relational
predicates provide complementary information and become especially useful under
geometric shifts. 
Results on more heterogeneous datasets, such as RIVAL10 and COCO, expose a limitation of
the presented model and motivate richer predicate sets.

\paragraph{Acknowledgments.}
This work was supported by a scholarship of the German Academic Exchange Service (DAAD) and by a Graduate Research Scholarship of the University of Waterloo.

\clearpage
\setcounter{footnote}{0}
\setcounter{table}{0}
\renewcommand{\thetable}{S\arabic{table}}
\renewcommand{\theHtable}{S\arabic{table}}
\setcounter{figure}{0}
\renewcommand{\thefigure}{S\arabic{figure}}
\renewcommand{\theHfigure}{S\arabic{figure}}
\setcounter{equation}{0}
\renewcommand{\theequation}{S\arabic{equation}}
\renewcommand{\theHequation}{S\arabic{equation}}
\twocolumn[\begin{center}{\Large\bf Neuro-Symbolic Out-of-Distribution Detection via Scene Graph Reasoning\\[0.3em]{\large Supplementary Material}\par}\vspace{2em}\end{center}]
\appendix

\section{Per-Dataset Breakdown}

\Cref{tab:breakdown-rival10,tab:breakdown-cub200,tab:breakdown-celeb-a} provide a per-OOD breakdown for the three in-distribution datasets.
Overall, the results show that SGR is strongest when the ID domain has stable object-level structure, and weaker when the relevant distinction cannot be captured reliably by the extracted predicate representation.

\subsection{RIVAL10}

For RIVAL10, \cref{tab:breakdown-rival10} shows substantial variation across
OOD datasets. Standalone SGR performs particularly poorly on Places365 and
ImageNet-O, while achieving much stronger results on iNaturalist and FoolingImages.
This is consistent with RIVAL10 itself being comparatively heterogeneous:
OOD datasets containing diverse natural objects and scenes can induce predicate
structures that overlap with those observed in ID images. ViM is the stronger
standalone detector on average, while SGR+ViM achieves the best mean AUROC and
FPR95, indicating that the structural signal remains complementary to
latent-space statistics.

\begin{table*}[t]\centering
\caption{Per-OOD breakdown on RIVAL10 (ID). Each cell: AUROC$\uparrow$ / FPR95$\downarrow$ (\%). Best per column in \textbf{bold}.}
\label{tab:breakdown-rival10}
\setlength{\tabcolsep}{3pt}\resizebox{0.7\linewidth}{!}{%
\begin{tabular}{lccccc|c}
\hline
Method & Places365 & iNaturalist & ImageNet-O & FoolingImages & NINCO & \textbf{Mean} \\
\hline
MSP~\cite{supp:hendrycks2016baseline} & 94.9/100.0 & 94.2/12.8 & 95.5/12.8 & 95.9/12.8 & 90.4/100.0 & 94.2/47.7 \\
EBO~\cite{supp:liu2020energy} & 96.8/13.6 & 96.1/13.4 & 98.0/8.3 & 97.9/7.9 & 94.9/23.3 & 96.8/13.3 \\
DICE~\cite{supp:sun2022dice} & 96.5/16.1 & 96.3/15.0 & 98.3/7.5 & 98.3/6.4 & 94.9/24.9 & 96.9/14.0 \\
NCI~\cite{supp:liu2025detecting} & 96.0/18.4 & 97.3/9.1 & 98.1/7.2 & 99.2/3.7 & 94.3/29.9 & 97.0/13.7 \\
Mahalanobis~\cite{supp:lee2018simple} & 88.3/37.8 & 88.6/36.9 & 97.2/15.3 & 99.3/2.4 & 90.4/37.2 & 92.8/25.9 \\
ViM~\cite{supp:wang2022vim} & 96.4/14.4 & 98.4/5.7 & \textbf{98.9}/\textbf{4.9} & 99.5/1.9 & 96.8/13.4 & 98.0/8.1 \\
SHE~\cite{supp:zhang2022out} & 95.7/19.4 & 98.0/8.6 & 96.9/14.3 & 96.2/19.5 & 95.2/21.1 & 96.4/16.6 \\
KNN~\cite{supp:sun2022out} & 93.0/25.1 & 95.4/16.2 & 97.2/11.7 & 99.0/3.7 & 93.5/25.0 & 95.6/16.4 \\
fDBD~\cite{supp:liu2023fast} & 96.7/13.8 & 98.2/6.1 & 98.7/5.4 & 99.3/3.5 & 96.3/16.4 & 97.8/9.0 \\
GEN~\cite{supp:liu2023gen} & \textbf{97.0}/\textbf{12.6} & 96.2/12.7 & 97.9/9.0 & 98.0/8.6 & 94.8/23.3 & 96.8/13.2 \\
NECO~\cite{supp:ben2024neco} & 92.8/25.3 & 84.4/44.4 & 98.3/8.8 & 99.3/3.6 & 92.0/31.4 & 93.4/22.7 \\
MCM~\cite{supp:ming2022delving} & 96.6/19.9 & \textbf{99.5}/2.4 & 98.3/5.6 & \textbf{99.8}/0.9 & 96.5/15.5 & 98.1/8.8 \\
\rowcolor{gray!5} SGR (ours) & 79.8/87.6 & 97.0/12.1 & 90.1/55.7 & 98.0/12.2 & 92.5/41.7 & 91.5/41.9 \\
\rowcolor{gray!5} SGR+ViM (ours) & 95.7/18.1 & 99.4/\textbf{2.1} & 98.7/6.4 & \textbf{99.8}/\textbf{0.5} & \textbf{98.4}/\textbf{8.5} & \textbf{98.4}/\textbf{7.1} \\
\hline
\end{tabular}
}\end{table*}

\subsection{CUB-200}

For CUB-200, \cref{tab:breakdown-cub200} shows consistently strong performance
for SGR across most OOD datasets. Standalone SGR outperforms all neural
baselines on average, with particularly strong results on Places365,
iNaturalist, ImageNet-O, and FoolingImages; NINCO is comparatively more
challenging. Combining SGR with ViM improves or matches the AUROC on all
five OOD datasets and yields the best mean AUROC and FPR95. These results are
consistent with fine-grained bird images exhibiting regular part-level
structure that can be captured effectively by predicates over detected objects,
attributes, and bounding-box properties.

\begin{table*}[t]\centering
\caption{Per-OOD breakdown on CUB-200 (ID). Each cell: AUROC$\uparrow$ / FPR95$\downarrow$ (\%). Best per column in \textbf{bold}.}
\label{tab:breakdown-cub200}
\setlength{\tabcolsep}{3pt}\resizebox{0.7\linewidth}{!}{%
\begin{tabular}{lccccc|c}
\hline
Method & Places365 & iNaturalist & ImageNet-O & FoolingImages & NINCO & \textbf{Mean} \\
\hline
MSP~\cite{supp:hendrycks2016baseline} & 89.6/37.7 & 85.8/45.3 & 85.2/46.8 & 84.9/47.9 & 85.8/46.2 & 86.3/44.8 \\
EBO~\cite{supp:liu2020energy} & 96.6/16.6 & 94.6/23.8 & 91.8/38.3 & 90.5/41.5 & 93.6/26.6 & 93.4/29.4 \\
DICE~\cite{supp:sun2022dice} & 97.0/15.4 & 96.4/18.9 & 92.7/37.1 & 92.5/36.9 & 94.8/24.8 & 94.7/26.6 \\
NCI~\cite{supp:liu2025detecting} & 97.4/12.5 & 97.1/13.6 & 95.8/18.8 & 97.4/12.2 & 95.7/18.1 & 96.7/15.0 \\
Mahalanobis~\cite{supp:lee2018simple} & 85.2/51.3 & 81.2/58.9 & 94.7/28.3 & 98.8/5.5 & 86.6/50.7 & 89.3/38.9 \\
ViM~\cite{supp:wang2022vim} & 98.0/9.3 & 96.0/16.2 & 98.9/5.5 & 99.8/0.7 & 96.8/14.2 & 97.9/9.2 \\
SHE~\cite{supp:zhang2022out} & 92.3/44.5 & 95.0/30.9 & 86.5/68.4 & 91.0/47.9 & 90.4/50.7 & 91.0/48.5 \\
KNN~\cite{supp:sun2022out} & 61.3/72.7 & 72.2/63.1 & 72.9/66.6 & 88.9/41.0 & 66.5/71.1 & 72.4/62.9 \\
fDBD~\cite{supp:liu2023fast} & 97.4/12.6 & 97.1/14.3 & 95.9/18.6 & 97.7/11.3 & 95.8/17.8 & 96.8/14.9 \\
GEN~\cite{supp:liu2023gen} & 90.8/34.5 & 87.9/42.5 & 87.0/44.8 & 86.7/45.3 & 87.7/43.4 & 88.0/42.1 \\
NECO~\cite{supp:ben2024neco} & 92.6/35.0 & 77.7/71.6 & 95.9/21.6 & 98.0/9.7 & 88.4/50.6 & 90.5/37.7 \\
MCM~\cite{supp:ming2022delving} & 73.1/76.7 & 80.7/68.1 & 58.7/85.3 & 81.4/63.4 & 62.2/85.7 & 71.2/75.9 \\
\rowcolor{gray!5} SGR (ours) & 99.8/\textbf{0.0} & \textbf{99.9}/\textbf{0.0} & 99.2/0.4 & \textbf{100.0}/\textbf{0.0} & 96.9/18.7 & 99.1/3.9 \\
\rowcolor{gray!5} SGR+ViM (ours) & \textbf{100.0}/0.1 & \textbf{99.9}/0.1 & \textbf{99.8}/\textbf{0.1} & \textbf{100.0}/\textbf{0.0} & \textbf{99.5}/\textbf{2.4} & \textbf{99.8}/\textbf{0.5} \\
\hline
\end{tabular}
}\end{table*}

\subsection{Celeb-A}
For Celeb-A, \cref{tab:breakdown-celeb-a} shows near-perfect SGR performance
across all five OOD datasets. Face images exhibit highly regular semantic and
spatial layouts, making deviations from normal face structure particularly
detectable in the predicate representation. SGR already achieves \pval{celeb-a/llm/sgr/auroc} mean
AUROC and \pval{celeb-a/llm/sgr/fpr95} FPR95, and fusion with ViM further improves these results to
\pval{celeb-a/llm/sgr+vim-w/auroc} AUROC and \pval{celeb-a/llm/sgr+vim-w/fpr95} FPR95.

In summary, the per-dataset breakdowns reinforce that SGR is most effective
when the ID domain exhibits reliable object-centric regularities. Performance
is strongest on CUB-200 and Celeb-A, while the heterogeneous RIVAL10 setting
is more challenging for standalone symbolic reasoning. Across all three
datasets, combining SGR with ViM improves the mean results, supporting the
complementarity of predicate-space and latent-space OOD signals.

\begin{table*}[t]\centering
\caption{Per-OOD breakdown on Celeb-A (ID). Each cell: AUROC$\uparrow$ / FPR95$\downarrow$ (\%). Best per column in \textbf{bold}.}
\label{tab:breakdown-celeb-a}
\setlength{\tabcolsep}{3pt}\resizebox{0.7\linewidth}{!}{%
\begin{tabular}{lccccc|c}
\hline
Method & Places365 & iNaturalist & ImageNet-O & FoolingImages & NINCO & \textbf{Mean} \\
\hline
MSP~\cite{supp:hendrycks2016baseline} & 90.5/100.0 & 97.3/2.6 & 89.4/100.0 & 94.5/100.0 & 92.0/100.0 & 92.7/80.5 \\
EBO~\cite{supp:liu2020energy} & 98.4/4.3 & 99.1/2.4 & 98.2/5.6 & 98.8/3.3 & 98.5/4.5 & 98.6/4.1 \\
DICE~\cite{supp:sun2022dice} & 99.5/2.8 & 99.9/0.7 & 99.2/4.5 & 99.7/1.7 & 99.3/3.6 & 99.5/2.7 \\
NCI~\cite{supp:liu2025detecting} & 99.5/2.1 & 99.8/1.0 & 99.0/4.3 & 99.5/2.2 & 99.3/3.2 & 99.4/2.6 \\
Mahalanobis~\cite{supp:lee2018simple} & 99.8/0.9 & 99.9/0.4 & 99.8/0.6 & 99.9/0.3 & 99.7/0.9 & 99.8/0.6 \\
ViM~\cite{supp:wang2022vim} & 99.9/0.5 & \textbf{100.0}/0.1 & \textbf{99.9}/0.6 & \textbf{100.0}/0.2 & 99.9/0.5 & 99.9/0.4 \\
SHE~\cite{supp:zhang2022out} & 99.6/1.7 & 99.7/1.3 & 99.1/3.8 & 99.6/1.8 & 99.3/2.9 & 99.5/2.3 \\
KNN~\cite{supp:sun2022out} & 96.2/21.0 & 99.0/4.2 & 96.3/21.0 & 99.3/2.4 & 96.4/21.7 & 97.4/14.0 \\
fDBD~\cite{supp:liu2023fast} & 98.7/3.2 & 99.3/1.7 & 98.6/4.3 & 99.1/2.5 & 98.8/3.5 & 98.9/3.1 \\
GEN~\cite{supp:liu2023gen} & 98.1/4.4 & 99.1/2.4 & 97.4/5.7 & 98.5/3.4 & 98.0/4.6 & 98.2/4.1 \\
NECO~\cite{supp:ben2024neco} & 73.7/50.7 & 80.7/44.9 & 81.7/46.1 & 89.6/39.5 & 76.0/54.5 & 80.3/47.1 \\
MCM~\cite{supp:ming2022delving} & 97.8/9.2 & 99.5/1.2 & 99.0/1.4 & 99.8/0.4 & 99.3/0.8 & 99.1/2.6 \\
\rowcolor{gray!5} SGR (ours) & 99.6/0.5 & \textbf{100.0}/\textbf{0.0} & 99.7/0.1 & 99.9/\textbf{0.0} & 99.9/0.1 & 99.8/0.1 \\
\rowcolor{gray!5} SGR+ViM (ours) & \textbf{100.0}/\textbf{0.1} & \textbf{100.0}/\textbf{0.0} & \textbf{99.9}/\textbf{0.0} & \textbf{100.0}/\textbf{0.0} & \textbf{100.0}/\textbf{0.0} & \textbf{100.0}/\textbf{0.0} \\
\hline
\end{tabular}
}\end{table*}

\section{Implementation Details}
\label{sec:implementation-details}

We provide additional implementation details for the perception pipeline,
constraint sampling, MLN parameter fitting, classifier training, and data
splits. Complete configuration files and code are available online.\footnote{\url{https://github.com/kkirchheim/sgr-ood}}

\paragraph{Grounding DINO.}
For all three main datasets, we use the pretrained
\texttt{IDEA-Research/grounding-dino-base} checkpoint without fine-tuning.
The box-confidence threshold is $0.2$ for all datasets.
We remove detections whose returned textual labels do not match the supplied
object prompts and merge overlapping detections with identical labels when
their bounding-box IoU exceeds $0.4$.
The remaining detections are ranked by confidence and at most
$\kappa$ objects are retained.

Each image is queried with the complete dataset-specific prompt set.
RIVAL10 uses 28 primarily object- and part-level prompts, Celeb-A uses 17
face- and accessory-related prompts, while CUB-200 uses 53 attribute-qualified
prompts that directly encode object parts together with properties such as
color or pattern.
The exact prompt sets are listed in \cref{tab:dino-prompts}.

\begin{table*}[t]
\centering
\caption{Dataset-specific text prompts supplied to Grounding DINO. Each image is
processed once using the complete prompt list for its dataset.}
\label{tab:dino-prompts}
\small
\begin{tabular}{p{0.10\linewidth}p{0.85\linewidth}}
\toprule
\textbf{Dataset} & \textbf{Grounding DINO prompts} \\
\midrule

RIVAL10 &
\texttt{wing, beak, eye, leg, wheel, horns, ear, tail, truck, car, plane, ship,
cat, dog, horse, zebra, deer, frog, bird, text, head, water, license plate,
road, branch, tongue, chimney, sail} \\[2mm]

CUB-200 &
\texttt{a bird, a grey beak, a black beak, a yellow beak,
a brown wing, a grey wing, a yellow wing, a black wing,
a white wing, brown upperparts, grey upperparts, yellow upperparts,
black upperparts, white upperparts, buff upperparts, brown underparts,
grey underparts, black underparts, white underparts,
a solid breast pattern, a striped breast pattern,
a multi colored breast pattern, a brown back, a grey back,
a yellow back, a black back, a white back, a buff back,
a brown tail, a grey tail, a black tail, a white tail,
a yellow tail, a plain head pattern, a brown breast,
a grey breast, a yellow breast, a black breast, a white breast,
a grey throat, a yellow throat, a black throat, a white throat,
a black eye, a grey leg, a black leg, a yellow leg,
a brown belly, a grey belly, a yellow belly, a black belly,
a white belly, a buff belly
} \\[2mm]

Celeb-A &
\texttt{an eye, face, head, mouth, an ear, nose, forehead, chin, woman, man,
neck, hat, an earring, necklace, tie, scarf, hair} \\

\bottomrule
\end{tabular}
\end{table*}

\paragraph{LLM-Guided Constraint Sampling.}
The final knowledge bases are obtained using Qwen3-8B
(\texttt{Qwen/Qwen3-8B}) with temperature $1.0$ and reasoning mode disabled.

Each LLM prompt contains two ID scene graph examples, the available predicates and values, the existing
constraints, and the syntactic requirements; the full prompts are part of the released code.
The prompt additionally contains a qualitative diversity instruction that asks
the LLM to avoid repeatedly generating the same type of constraint when the
existing knowledge base is already homogeneous. %

Every generated response is parsed and compiled before it can enter a knowledge
base. Invalid or unparsable constraints are discarded and a fresh LLM sample is
requested, for at most 10 sampling attempts.
Batch sampling additionally removes duplicate responses before compilation.
If single-constraint sampling fails to produce a valid constraint within these
10 attempts, the corresponding constraint is sampled using the uniform random
sampler instead.
If batch sampling produces fewer valid constraints than requested after
10 attempts, the valid subset is retained without further padding.

The evolutionary search uses a population of 1000 knowledge bases for
100 generations. Each initial individual requests 10 constraints.
Mutation and survival rates are both $0.5$, and uniform crossover independently
retains each parental constraint with probability $0.5$.
The final reported knowledge base is the Pareto-optimal individual with the
highest AUROC.
The selected LLM-guided knowledge bases contain \pval{rival10/kb-llm/n-constraints}, \pval{cub200/kb-llm/n-constraints}, and \pval{celeb-a/kb-llm/n-constraints} constraints for
RIVAL10, CUB-200, and Celeb-A, respectively, and are listed in
\cref{sec:learned-kbs}.
Qwen3-8B~\cite{supp:yang2025qwen3} is served in bf16 by vLLM~\cite{supp:kwon2023efficient}; optimization time is dominated by LLM inference.

\paragraph{MLN Parameter Fitting.}
For every candidate knowledge base, MLN weights are fitted on the ID training
structures by maximizing pseudo-likelihood~\cite{supp:besag1975statistical}.
We use PyTorch~\cite{supp:paszke2019pytorch} L-BFGS~\cite{supp:liu1989limited} with learning rate $0.1$,
\texttt{max\_iter=5}, and the strong-Wolfe line search; all other optimizer parameters retain their PyTorch
defaults, including gradient tolerance $10^{-7}$, change tolerance $10^{-9}$, and
history size 100.
Starting from zero, optimization performs one
\texttt{LBFGS.step} call whose closure computes the negative mean
pseudo-log-likelihood and its gradient.
Thus, each candidate requires at most five quasi-Newton iterations.
Because the scene structures are precomputed and the MLN has only one scalar
parameter per constraint, MLN fitting is inexpensive relative to LLM sampling.

\paragraph{Classifier Training.}
All neural OOD baselines for a dataset use the same trained classifier.
The main experiments use an ImageNet-pretrained ResNet-50.
We resize inputs to $224\times224$ and normalize them using ImageNet statistics.
Optimization uses SGD with learning rate $0.01$, momentum $0.9$, Nesterov
momentum, and weight decay $10^{-5}$.
A cosine-annealing schedule is updated after every optimization step with
$T_{\max}$ equal to the total number of training batches across all epochs.

RIVAL10 is trained for 10 epochs with batch size 32 and no data augmentation.
CUB-200 is trained for 50 epochs with batch size 16 and applies random
horizontal flipping with probability $0.5$ together with color jitter
(brightness, contrast, and saturation $0.2$; hue $0.1$).
Celeb-A is trained for 50 epochs with batch size 32 and no augmentation.
The ResNet-18~\cite{supp:he2016deep} and ViT~\cite{supp:dosovitskiy2020image} backbone experiments use the same dataset-specific
training schedules; the backbone architecture is the only changed training
configuration.

\paragraph{Data Splits.}
The ID train/test splits contain 21,098/5,286 images for RIVAL10,
5,994/5,794 images for CUB-200, and 150,000/50,000 images for Celeb-A.
DTD Textures~\cite{supp:cimpoi2014describing} provides 5,640 OOD images for constraint optimization and is
never used as an OOD test distribution.

\section{Learned Knowledge Bases}
\label{sec:learned-kbs}

To further analyze the effect of the constraint proposal mechanism, we list the
knowledge bases selected from random and LLM-guided sampling (\cref{fig:kb-rival10,fig:kb-celeba,fig:kb-cub200}).
Beyond the quantitative differences, the LLM-generated
knowledge bases tend to combine semantically related objects, attributes, and
relations, whereas random constraints are more often syntactically valid but
lack an obvious semantic interpretation.
This suggests that the LLM provides a useful semantic prior over the constraint
space.

\begin{figure}[t]
\small

\noindent\textbf{RIVAL10 -- Random sampling.}
\begin{constraintbox}
\input{generated-textures-v1fix/kb-rival10-random}%
\end{constraintbox}

\noindent\textbf{RIVAL10 -- LLM-guided sampling.}
\begin{constraintbox}
\input{generated-textures-v1fix/kb-rival10-llm}%
\end{constraintbox}

\caption{Selected RIVAL10 knowledge bases obtained with random and LLM-guided
constraint sampling, with the learned weight $w_i$ of each constraint.}
\label{fig:kb-rival10}
\end{figure}

\begin{figure}[t]
\small

\noindent\textbf{CUB-200 -- Random sampling.}
\begin{constraintbox}
\input{generated-textures-v1fix/kb-cub200-random}%
\end{constraintbox}

\noindent\textbf{CUB-200 -- LLM-guided sampling.}
\begin{constraintbox}
\input{generated-textures-v1fix/kb-cub200-llm}%
\end{constraintbox}

\caption{Selected CUB-200 knowledge bases obtained with random and LLM-guided
constraint sampling, with the learned weight $w_i$ of each constraint.}
\label{fig:kb-cub200}
\end{figure}

\begin{figure}[t]
\small

\noindent\textbf{Celeb-A -- Random sampling.}
\begin{constraintbox}
\input{generated-textures-v1fix/kb-celeb-a-random}%
\end{constraintbox}

\noindent\textbf{Celeb-A -- LLM-guided sampling.}
\begin{constraintbox}
\input{generated-textures-v1fix/kb-celeb-a-llm}%
\end{constraintbox}

\caption{Selected Celeb-A knowledge bases obtained with random and LLM-guided
constraint sampling, with the learned weight $w_i$ of each constraint.}
\label{fig:kb-celeba}
\end{figure}

\paragraph{Qualitative Comparison.}
The LLM-generated constraints are arguably more semantically coherent and
human-interpretable than their randomly sampled counterparts.
Most are tied to an object type and encode plausible part--whole or layout
knowledge, e.g., eyes inside heads and birds, the nose above the mouth, or
$\forall x.\, \textsc{eye}(x) \rightarrow \textsc{small}(x)$.
Random sampling, in contrast, more frequently produces constraints over all
objects regardless of type ($\forall x.\, \textsc{square}(x)$), arbitrary
associations ($\forall x.\, \textsc{large}(x) \rightarrow \textsc{deer}(x)$),
or unsatisfiable combinations
($\forall x.\, \textsc{large}(x) \land \textsc{medium}(x)$, which receives
weight zero).
Although this assessment is necessarily qualitative, it supports the
interpretation that the LLM, which also sees ID scene graph examples, provides
a more informed sampling distribution over the constraint space than uniform
sampling.

\section{Domain-Size Normalization}

Because the partition function depends on the number of detected objects (\cref{eq:mln}), energies are directly comparable only between structures of the same domain size; across domain sizes, raw grounding counts additionally reflect how many objects were detected.
Because the SGR score uses raw grounding counts, it is not invariant to the
number of detected objects. We therefore compare it with a variant in which,
following Schulte~\cite{supp:schulte2011tractable}, each constraint contributes the
fraction of its groundings that are satisfied instead of their number
(cf.\ the relational marginals of~\cite{supp:kuzelka2018relational}); constraints
without grounded variables are unaffected.
As shown in \cref{tab:domain-size-mln}, normalization does not improve
performance on any dataset and substantially degrades it on RIVAL10. There, the
universal constraints are implications such as
$\forall x.\, \textsc{eye}(x) \rightarrow \textsc{small}(x)$, which every non-eye
object satisfies trivially, so their raw counts also reflect the number of
detected objects. Normalization removes this information, which supports our
choice of raw counts.

\begin{table}[t]
\centering
\caption{Raw versus domain-size-normalized grounding counts.
Values are AUROC/FPR95 (\%).}
\label{tab:domain-size-mln}
\resizebox{0.8\columnwidth}{!}{%
\begin{tabular}{lccc}
\toprule
\textbf{Method} & \textbf{Celeb-A} & \textbf{CUB-200} & \textbf{RIVAL10} \\
\midrule
SGR (counts) & \textbf{99.82}/\textbf{0.15} & \textbf{99.14}/\textbf{3.86} & \textbf{91.48}/\textbf{41.86} \\
SGR (normalized) & 99.80/0.18 & 99.05/4.27 & 83.60/55.30 \\
\bottomrule
\end{tabular}
}
\end{table}

\section{Robustness to Perception Errors}
\label{sec:perception-corruption}

SGR relies on an open-vocabulary perception model to extract object detections before constructing the symbolic representation. 
Since the evaluation datasets generally do not provide ground-truth annotations for the objects and attributes queried from Grounding DINO, directly measuring its rates of missed detections, false positives, or incorrect labels would require additional manual annotation.
Instead, we analyze how such errors propagate through SGR by introducing controlled perturbations into the already extracted Grounding DINO detections and measuring the resulting degradation in OOD detection performance.

\paragraph{Corruption Protocol.}
Corruptions are applied directly to the raw detections
\(d_j=\langle s_j,l_j,b_j\rangle\), before any unary or binary predicates are computed.
Consequently, the unchanged scene graph construction pipeline propagates the perturbations to all downstream predicates.
We consider three representative perception errors:

\begin{enumerate}
    \item \textbf{Drop} simulates missed detections by independently removing every detected object with probability \(p\).
    \item \textbf{Relabel} simulates semantic classification errors by replacing the label of each detection with probability \(p\). The replacement is sampled uniformly from the corresponding dataset's detector-prompt vocabulary, excluding the original label.
    \item \textbf{Box jitter} simulates localization errors by perturbing each bounding box relative to its own size. For a box with position \((x,y)\), width \(w\), and height \(h\), we use
    \[
        x' = x + \epsilon_x w,\qquad
        y' = y + \epsilon_y h,
    \]
    \[
        w' = w(1+\epsilon_w),\qquad
        h' = h(1+\epsilon_h),
    \]
    where \(\epsilon_x,\epsilon_y,\epsilon_w,\epsilon_h
    \sim\mathcal{N}(0,\sigma^2)\).
    Boxes are subsequently clipped to valid image bounds.
\end{enumerate}
\noindent
For Drop and Relabel, we evaluate
\(p\in\{0,0.1,0.25,0.5\}\), while Box jitter uses
\(\sigma\in\{0,0.05,0.1,0.2\}\).
The zero-corruption setting reproduces the clean evaluation and serves as a consistency check.

\paragraph{Evaluation Setup.}
We perform the study on Celeb-A, CUB-200, and RIVAL10.
Only test-time detections are corrupted: the ID test split and all five standard OOD datasets are perturbed, whereas the ID training structures used to fit the MLN weights remain unchanged.
Thus, the experiment models a fixed detector deployed under increasingly noisy perception rather than adapting the symbolic model for each corruption level.
For each dataset and corruption setting, we evaluate the full SGR model together with its unary-only and relational-only variants.
Performance is reported as mean AUROC and FPR95 over the five OOD datasets.

\begin{figure*}[t]
    \includegraphics[width=\textwidth]{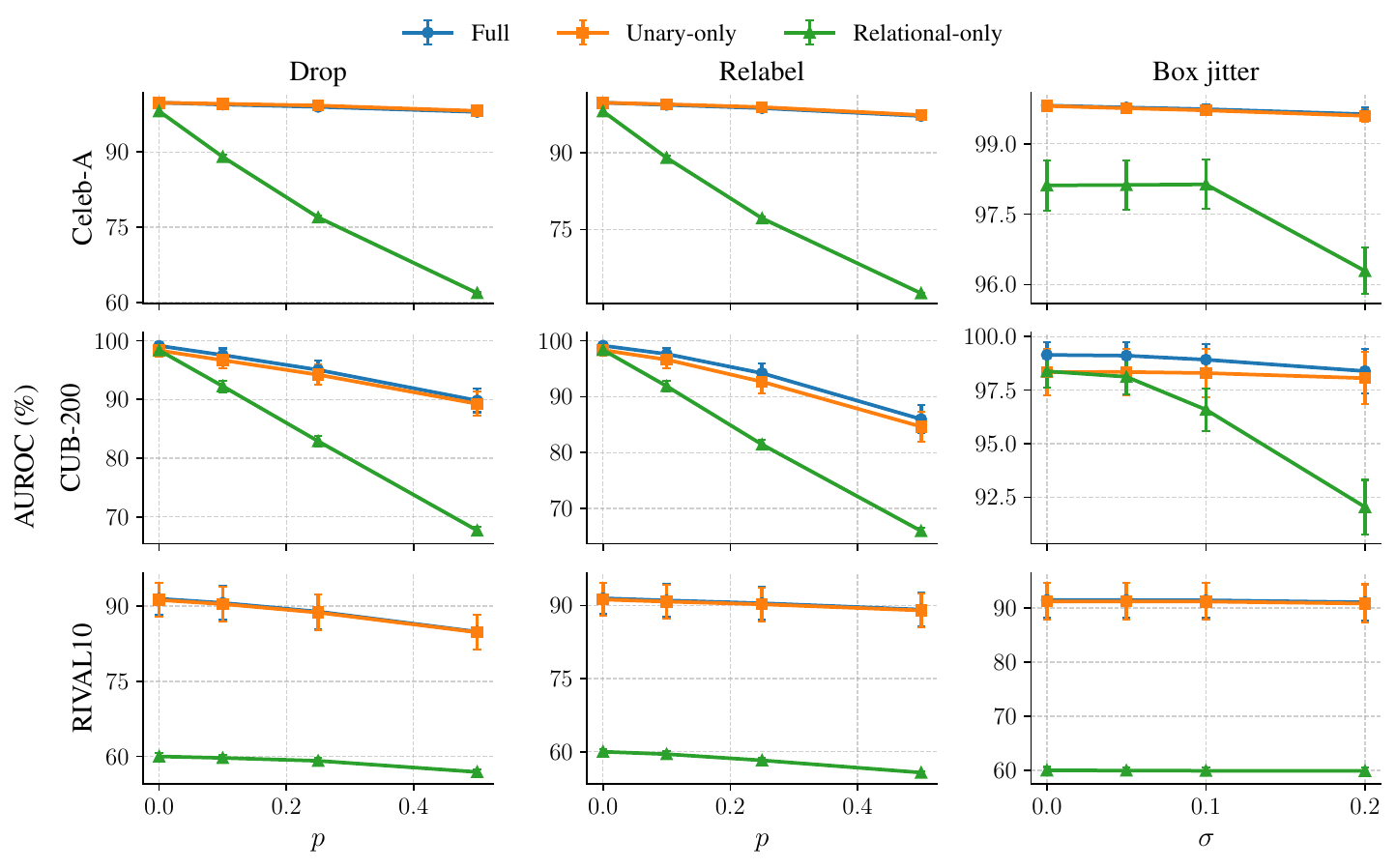}
    \caption{
    Robustness of SGR to controlled perception errors.
    Curves show mean AUROC over the five OOD datasets for the full, unary-only, and relational-only variants under missed detections (Drop), semantic errors (Relabel), and localization errors (Box jitter).
    Error bars indicate variability across the evaluated OOD datasets.
    }
    \label{fig:perception-corruption}
\end{figure*}

\paragraph{Results.}
As shown in \cref{fig:perception-corruption}, the full SGR model degrades gracefully under all three corruption types.
Its behavior closely follows the unary-only variant.
Box jitter causes almost no degradation, and under the strongest Drop and Relabel perturbations the loss remains small on Celeb-A but becomes substantial on CUB-200 and, for Drop, on RIVAL10.
This indicates that the dominant unary evidence is robust to localization errors, whereas missing and mislabeled detections remove the evidence the knowledge bases rely on.

All three selected knowledge bases contain relational constraints.
Under Drop and Relabel corruption, their relational-only variants degrade far more than the unary-only variants: at $p=0.5$, relational-only AUROC falls from \pval{celeb-a/corrupt-llm/drop-0/relations-only/auroc} to \pval{celeb-a/corrupt-llm/drop-0.5/relations-only/auroc} (Drop) and \pval{celeb-a/corrupt-llm/relabel-0.5/relations-only/auroc} (Relabel) on Celeb-A, and from \pval{cub200/corrupt-llm/drop-0/relations-only/auroc} to \pval{cub200/corrupt-llm/drop-0.5/relations-only/auroc} and \pval{cub200/corrupt-llm/relabel-0.5/relations-only/auroc} on CUB-200.
This behavior is expected because a binary relation depends jointly on two detected objects: deleting or incorrectly labeling either endpoint can invalidate the corresponding relational evidence.
Consequently, independent per-object corruption compounds when constructing binary predicates.

Box jitter also degrades the relational-only variant (to \pval{celeb-a/corrupt-llm/boxjitter-0.2/relations-only/auroc} on Celeb-A and \pval{cub200/corrupt-llm/boxjitter-0.2/relations-only/auroc} on CUB-200 at $\sigma=0.2$), since localization noise can change the relative position of nearby objects, while the full model is almost unaffected.
On RIVAL10, the relational-only variant is weak even without corruption (\pval{rival10/corrupt-llm/drop-0/relations-only/auroc} AUROC).

Overall, these results show that perception errors do propagate into the symbolic representation (as expected), but that the complete SGR model remains comparatively robust.
The more fragile relational component contributes complementary information when reliable spatial structure is available, while the dominant unary component provides a comparatively stable signal under imperfect detections.

\section{Fusion Rule}

We compare multiplicative fusion with additive, minimum, and maximum fusion, and with weighted additive fusion whose weight is selected on the tuning set (linear interpolation $\alpha\hat{S}_{\text{SGR}}+(1-\alpha)\hat{S}_f$, or two free weights in $[-1,1]$), in \cref{tab:fusion-ablation}.

Additive fusion performs marginally better than the multiplicative variant across all three datasets, while minimum and maximum fusion are weaker on RIVAL10 and CUB-200. The tuned weights improve further on these two datasets, and both weighted variants select the same direction. We use the interpolated weighted rule in the main experiments: it performs on par with the free variant on RIVAL10 and CUB-200, while all rules are close to the ceiling on Celeb-A. Overall, the results indicate that the benefit of combining SGR and ViM is not specific to a particular fusion operator.

\begin{table}[t]
\centering
\caption{Ablation of SGR+ViM fusion rules. Values are AUROC/FPR95 (\%).}
\label{tab:fusion-ablation}
\resizebox{0.9\columnwidth}{!}{%
\begin{tabular}{lccc}
\toprule
\textbf{Fusion} & \textbf{RIVAL10} & \textbf{CUB-200} & \textbf{Celeb-A} \\
\midrule
Multiplicative & 97.12/15.19 & 99.50/2.03 & 99.94/\textbf{0.01} \\
Additive & 97.30/13.28 & 99.77/1.01 & \textbf{99.99}/\textbf{0.01} \\
Minimum & 95.74/28.50 & 99.15/3.82 & 99.84/0.04 \\
Maximum & 96.06/15.82 & 98.98/2.27 & \textbf{99.99}/0.03 \\
Weighted (interp.) & 98.40/7.12 & \textbf{99.85}/\textbf{0.55} & 99.98/0.02 \\
Weighted (free) & \textbf{98.43}/\textbf{6.97} & \textbf{99.85}/\textbf{0.55} & 99.98/0.02 \\
\bottomrule
\end{tabular}
}
\end{table}

\section{Combination with Neural Detectors}

To assess whether SGR provides complementary information beyond ViM, we also
combine it with several additional neural OOD detectors using the same
weighted fusion rule, with $\alpha$ selected separately for each detector on the same tuning set. \Cref{tab:fusion-generalization-neural} shows
that SGR improves AUROC over every standalone detector on all three datasets.

The gains are particularly pronounced when the neural detector is weak on a
given domain, e.g., MCM on CUB-200, where fusion improves AUROC by \pval{cub200/llm/sgr+mcm/gain} points.
Even for already strong detectors such as ViM, SGR still yields consistent
improvements. This supports the view that predicate-space reasoning captures
OOD information that is complementary to a range of neural scoring functions,
rather than being specific to ViM.

\begin{table*}[t]
\centering
\caption{SGR combined with additional OOD detectors beyond ViM. Values are AUROC$\uparrow$/FPR95$\downarrow$ (\%); $\Delta$AUROC is the gain over the standalone neural detector.}
\label{tab:fusion-generalization-neural}
\resizebox{0.8\linewidth}{!}{%
\begin{tabular}{l ccc ccc ccc}
\toprule
& \multicolumn{3}{c}{\textbf{RIVAL10}} & \multicolumn{3}{c}{\textbf{CUB-200}} & \multicolumn{3}{c}{\textbf{Celeb-A}} \\
\cmidrule(lr){2-4} \cmidrule(lr){5-7} \cmidrule(lr){8-10}
Detector & AUROC & FPR95 & $\Delta$AUROC & AUROC & FPR95 & $\Delta$AUROC & AUROC & FPR95 & $\Delta$AUROC \\
\midrule
SGR+MCM~\cite{supp:ming2022delving} & 98.72 & 6.31 & +0.59 & 99.18 & 3.74 & +27.99 & 99.94 & 0.01 & +0.86 \\
SGR+NCI~\cite{supp:liu2025detecting} & 98.43 & 6.88 & +1.44 & 99.76 & 0.99 & +3.09 & 99.99 & 0.02 & +0.58 \\
SGR+EBO~\cite{supp:liu2020energy} & 97.67 & 11.45 & +0.91 & 99.64 & 1.62 & +6.23 & 99.98 & 0.02 & +1.41 \\
SGR+DICE~\cite{supp:sun2022dice} & 97.33 & 13.30 & +0.46 & 99.65 & 1.54 & +4.96 & 99.99 & 0.01 & +0.48 \\
SGR+ViM~\cite{supp:wang2022vim} & 98.40 & 7.12 & +0.39 & 99.85 & 0.55 & +1.96 & 99.98 & 0.02 & +0.07 \\
\bottomrule
\end{tabular}

}%
\end{table*}

\section{Style Invariance}

\begin{figure*}[t]
    \centering

    \begin{subfigure}[t]{0.32\textwidth}
        \centering
        \includegraphics[width=0.7\linewidth]{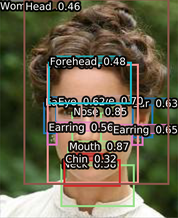}
        \caption{Original image}
        \label{fig:example-a}
    \end{subfigure}
    \hfill
         \begin{subfigure}[t]{0.32\textwidth}
        \centering
        \includegraphics[width=\linewidth]{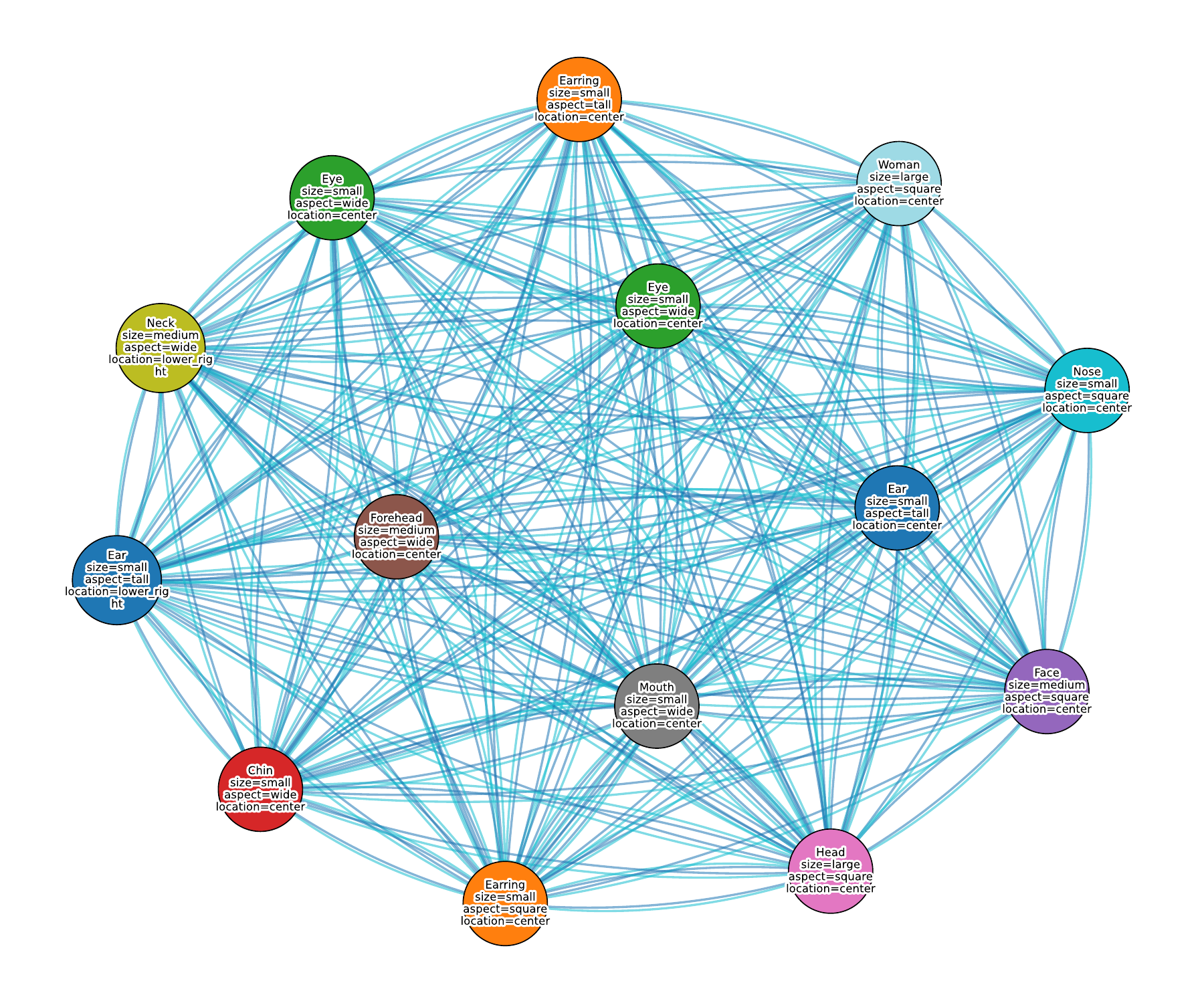}
        \caption{Scene representation}
        \label{fig:example-b}
    \end{subfigure}
    \hfill 
    \begin{subfigure}[t]{0.32\textwidth}
        \centering
        \includegraphics[width=0.7\linewidth]{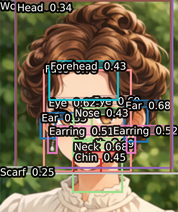}
        \caption{Style-transferred image}
        \label{fig:example-c}
    \end{subfigure}
    
    \caption{(a) Example image from Celeb-A with corresponding Grounding DINO detections. (b) Graph visualization of the resulting scene representation $\mathcal{M}$. (c) Style-transferred example image. Due to Grounding DINO's relative style invariance, both images may result in similar representations.}
    \label{fig:example-comparison}
\end{figure*}

\Cref{fig:example-comparison} illustrates an important limitation of SGR under covariate shift.
Because Grounding DINO is relatively invariant to changes in visual style, an original image and a style-transferred variant can yield similar object detections and therefore similar predicate structures.
This is desirable when stylistic variation is nuisance variation, but it can be limiting when the style shift itself should be treated as OOD.
In such cases, the symbolic representation may preserve the semantic layout while discarding appearance-level evidence of distribution shift.

This motivates the fusion with neural OOD detectors.
While SGR scores deviations in object-centric structure, latent-space detectors such as ViM remain sensitive to changes in texture, color statistics, rendering style, and other covariate shifts that need not alter the detected scene graph.
The combined detector therefore exploits complementary evidence: SGR captures semantic and structural inconsistencies, whereas ViM captures appearance-level discrepancies.

\section{Generalization between Backbones}

\Cref{tab:backbone-comparison} evaluates whether the benefit of SGR depends on
the classifier backbone used by the neural OOD detector. Since SGR operates on
the independently extracted predicate representation, its standalone score is
identical across ResNet-18, ResNet-50, and ViT. In contrast, ViM performance
varies with the underlying classifier.

Across all three datasets, combining SGR with ViM improves over standalone ViM
for each backbone. The gains are especially pronounced when ViM itself is
weaker, and SGR+ViM performs nearly identically with every backbone (within \pval{backbones/sgr+vim/auroc-spread-max} AUROC on each dataset), whereas standalone ViM varies by up to \pval{celeb-a/backbones/vim/auroc-spread} AUROC on Celeb-A.
This indicates that the symbolic SGR signal generalizes across classifier
architectures and remains complementary to backbone-dependent latent-space OOD
scores.

\begin{table}[t]
\centering
\caption{OOD detection performance (AUROC/FPR95) for ViM, SGR, and SGR+ViM across classification backbones. Best value per dataset in \textbf{bold}. All values in percent.}
\label{tab:backbone-comparison}
\resizebox{1.0\linewidth}{!}{%
\begin{tabular}{lccc}
\toprule
 \textbf{Detector} & \textbf{ResNet-18} & \textbf{ResNet-50} & \textbf{ViT} \\
\midrule
\multicolumn{4}{c}{\textbf{RIVAL10}} \\
\midrule
  ViM & 97.29 / 10.25 & 98.01 / 8.06 & 96.47 / 14.49 \\
  SGR & 91.48 / 41.86 & 91.48 / 41.86 & 91.48 / 41.86 \\
  SGR+ViM & 98.28 / 7.66 & 98.40 / \textbf{7.12} & \textbf{98.45} / 7.18 \\
\midrule
\multicolumn{4}{c}{\textbf{CUB-200}} \\
\midrule
  ViM & 94.40 / 20.98 & 97.89 / 9.15 & 94.65 / 22.64 \\
  SGR & 99.14 / 3.86 & 99.14 / 3.86 & 99.14 / 3.86 \\
  SGR+ViM & 99.70 / 1.11 & \textbf{99.85} / \textbf{0.55} & 99.76 / 0.82 \\
\midrule
\multicolumn{4}{c}{\textbf{Celeb-A}} \\
\midrule
  ViM & 99.90 / 0.46 & 99.91 / 0.38 & 95.15 / 14.53 \\
  SGR & 99.82 / 0.15 & 99.82 / 0.15 & 99.82 / 0.15 \\
  SGR+ViM & \textbf{99.98} / \textbf{0.01} & \textbf{99.98} / 0.02 & 99.94 / 0.09 \\
\bottomrule
\end{tabular}

}
\end{table}

\section{Convergence and Overfitting}

To assess convergence and potential overfitting during evolutionary
knowledge-base optimization, we record after each generation the test AUROC of
the individual with the highest validation AUROC in the current population.
Test performance is used only for this retrospective analysis and does not
influence selection or optimization.

\begin{figure}
    \includegraphics[width=\linewidth]{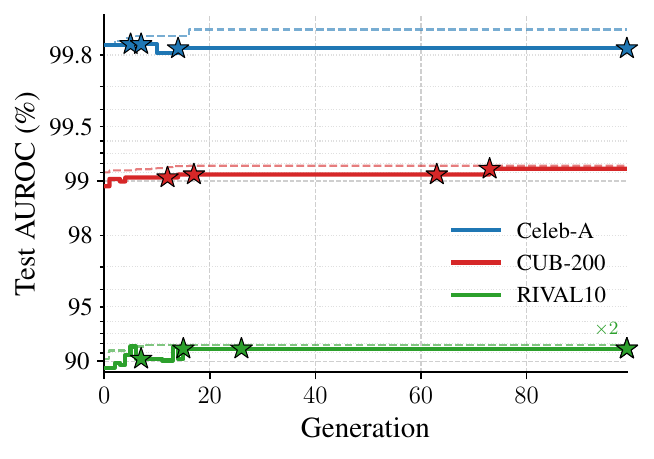}
    \caption{
        Convergence of evolutionary knowledge-base optimization.
        Solid: test AUROC, at each generation, of the individual with the highest
        validation AUROC; dashed: best test AUROC of any individual seen so far.
        The y-axis shows the test error on a logarithmic scale (labeled in AUROC).
        Stars mark the generation in which each knowledge base of the final Pareto
        frontier (validation AUROC vs.\ number of constraints) first appeared.
        Test AUROC is recorded only retrospectively and is never used for
        optimization or model selection.
    }
    \label{fig:optimization-convergence}
\end{figure}

As shown in \cref{fig:optimization-convergence}, the search reduces the test error
($100-\text{AUROC}$) of the selected knowledge base by
\pval{rival10/convergence/err-reduction-pct}\,\% on RIVAL10 and by
\pval{cub200/convergence/err-reduction-pct}\,\% on CUB-200, while Celeb-A stays at
\pval{celeb-a/convergence/final/test-auroc} AUROC.
On RIVAL10, the test AUROC fluctuates during the first
\pval{rival10/convergence/settled-gen} generations while the validation AUROC increases,
indicating mild overfitting to the validation set; afterwards, test performance does not degrade.
Many knowledge bases of the final Pareto frontier are found late:
\pval{convergence/pareto/n-after-50} of \pval{convergence/pareto/n-total} first appear after
generation 50, including the selected CUB-200 knowledge base, and
\pval{convergence/pareto/n-last-gen} in the last generation, whereas the selected Celeb-A and
RIVAL10 knowledge bases are found early. The late generations thus mainly extend the Pareto
frontier; whether a shorter search suffices depends on the dataset.

\section{Agentic Knowledge Base Search}
Instead of evolutionary search, we let a coding agent (Claude Opus~5.5) write the knowledge base.
In a sandbox with only the compiler, the MLN, and the ID training and Textures scene graphs
(no test data, knowledge bases, or results), it may score up to 30 knowledge bases with the search
objective and analyze the graphs between submissions, and then select one, favoring generalization
and conciseness over validation score.
As \cref{tab:claude-kbs} shows, its knowledge bases are far smaller (\pval{rival10/claude/n-constraints},
\pval{cub200/claude/n-constraints}, and \pval{celeb-a/claude/n-constraints} constraints).
They outperform evolutionary search on RIVAL10 (\pval{rival10/claude/sgr/auroc} vs.\
\pval{rival10/llm/sgr/auroc} AUROC) but fall behind on CUB-200 and Celeb-A; after fusion with ViM,
the differences between the three sources largely vanish.

\begin{table*}[t]
\centering
\caption{Knowledge bases by domain experts, by evolutionary search with LLM sampling, and by an
LLM agent (Claude Opus~5.5). \#Constraints for RIVAL10 / CUB-200 / Celeb-A.
AUROC/FPR95 (\%), mean over the five OOD test sets.}
\label{tab:claude-kbs}
\resizebox{0.9\textwidth}{!}{%
\begin{tabular}{llcccc}
\toprule
\textbf{Detector} & \textbf{KB} & \textbf{\#Constraints} & \textbf{RIVAL10} & \textbf{CUB-200} & \textbf{Celeb-A} \\
\midrule
SGR (ours) & Expert & 30 / 11 / 22 & 90.67/42.61 & 98.68/9.98 & 99.52/0.48 \\
SGR (ours) & Evolution+LLM (Qwen3-8B) & 13 / 7 / 12 & 91.48/41.86 & \textbf{99.14}/\textbf{3.86} & \textbf{99.82}/\textbf{0.15} \\
SGR (ours) & Claude agent (Opus 5.5) & 3 / 1 / 2 & \textbf{95.22}/\textbf{28.60} & 98.37/7.58 & 98.34/11.90 \\
\midrule
SGR+ViM (ours) & Expert & 30 / 11 / 22 & 98.32/7.58 & 99.82/0.64 & \textbf{99.98}/\textbf{0.02} \\
SGR+ViM (ours) & Evolution+LLM (Qwen3-8B) & 13 / 7 / 12 & 98.40/7.12 & \textbf{99.85}/\textbf{0.55} & \textbf{99.98}/\textbf{0.02} \\
SGR+ViM (ours) & Claude agent (Opus 5.5) & 3 / 1 / 2 & \textbf{98.55}/\textbf{6.82} & 99.65/1.33 & 99.97/0.07 \\
\midrule
ViM~\cite{supp:wang2022vim} & -- & -- & 98.01/8.06 & 97.89/9.15 & 99.91/0.38 \\
\bottomrule
\end{tabular}
}
\end{table*}

\section{Scene-Centric Evaluation on COCO}
\label{sec:coco}

To evaluate SGR beyond the more structurally regular domains considered in the
main experiments, we additionally use COCO~\cite{supp:lin2014microsoft} as an in-distribution dataset.
For the neural OOD baselines, we train a multi-label classifier to predict the
presence of COCO object categories in each image, and derive the corresponding
OOD scores from this classifier.
Knowledge-base optimization follows the main experiments, using DTD Textures
as held-out OOD data, except for a population of 100 knowledge bases, one ID
example per prompt, and $\kappa=8$.
Textures is excluded from the final evaluation; reported results are averaged
over Places365, iNaturalist, ImageNet-O, FoolingImages, and NINCO.

The knowledge base selected for COCO consists almost entirely of unary constraints: of its \pval{coco/kb-llm/n-constraints} constraints, only \pval{coco/kb-llm/n-relational} relate pairs of objects (a person left of a bicycle and a traffic light right of a stop sign).
This suggests that the simple bounding-box relations used in the current instantiation provide few regularities that hold across heterogeneous COCO scenes.

\begin{table}[t]
    \centering
    \caption{
        Mean OOD detection performance on COCO.
        Results are averaged over Places365, iNaturalist, ImageNet-O,
        FoolingImages, and NINCO; DTD Textures is used only for validation
        and is excluded from evaluation. All values are in percent.
    }
    \label{tab:coco-results}
    \setlength{\tabcolsep}{5pt}
    \renewcommand{\arraystretch}{1.05}
    \resizebox{0.6\columnwidth}{!}{%
    
\begin{tabular}{lcc}
    \toprule
    \textbf{Method} & \textbf{AUROC $\uparrow$} & \textbf{FPR95 $\downarrow$} \\
    \midrule
    NECO                     & \textbf{92.56} & \underline{28.72} \\
    KNN                      & \underline{91.98} & \textbf{26.21} \\
    SGR+ViM                  & 91.47 & 33.54 \\
    ViM                      & 91.00 & 37.92 \\
    SGR                      & 86.67 & 50.32 \\
    MSP                      & 82.33 & 66.78 \\
    NCI                      & 79.80 & 56.02 \\
    \bottomrule
\end{tabular}

    }
\end{table}

As shown in \cref{tab:coco-results}, standalone SGR reaches \pval{coco/sgr/auroc} AUROC and
\pval{coco/sgr/fpr95} FPR95 and does not outperform the strongest neural baselines.
Furthermore, fusion improves over ViM only marginally (\pval{coco/sgr+vim-w/auroc} vs.\ \pval{coco/vim/auroc} AUROC, \pval{coco/sgr+vim-w/fpr95} vs.\ \pval{coco/vim/fpr95} FPR95) and remains below NECO and KNN.
Together with the scarcity of relational constraints in the selected knowledge base,
these results indicate that the current geometry-based predicate representation
provides little additional OOD signal for heterogeneous COCO scenes.
This exposes an applicability boundary of the present SGR instantiation and
motivates richer semantic relation models for scene-level OOD detection.

\section{Equivalence to Scene Graphs}
\label{sec:scene-graph-equivalence}

We briefly show that the structures used by SGR are equivalent to scene graphs when restricted to unary and binary predicates.

\paragraph{Proposition.}
Let
\[
\mathcal{M}
=
\left\langle
D,
\left(P^1_\ell\right)_{\ell\in L_1},
\left(P^2_\ell\right)_{\ell\in L_2}
\right\rangle
\]
be a finite relational structure containing only unary predicates
\(P^1_\ell\subseteq D\) and binary predicates
\(P^2_\ell\subseteq D^2\).
Then \(\mathcal{M}\) can be represented as a scene graph without loss of
information, provided the scene graph may contain self-loops and multiple edges
with different labels between the same ordered pair of nodes. Conversely, every finite scene graph whose node annotations and
edge labels are interpreted as unary and binary relations induces such a
structure.

\paragraph{Proof.}
Given \(\mathcal{M}\), construct a directed labeled graph
\(G=(V,E)\) by assigning one node \(v_z\in V\) to every object \(z\in D\).
For every unary predicate \(P^1_\ell\), attach the label \(P^1_\ell\) to \(v_z\)
iff
\[
z\in P^1_\ell.
\]
Thus, unary predicates correspond exactly to node properties.

For every binary predicate \(P^2_\ell\), add a directed edge
\[
(v_{z_1},P^2_\ell,v_{z_2})
\]
iff
\[
(z_1,z_2)\in P^2_\ell.
\]
Hence binary predicates correspond exactly to labeled relations between pairs
of nodes. Multiple predicates may hold for the same node or pair of nodes, so
multiple node attributes and relation labels are preserved.

Conversely, given such a scene graph \(G\), let \(D\) contain one object for
each graph node. For every node label \(P^1_\ell\), define
\[
P^1_\ell
=
\{z\in D \mid v_z \text{ carries label } P^1_\ell\},
\]
and for every edge label \(P^2_\ell\), define
\[
P^2_\ell
=
\{(z_1,z_2)\in D^2
\mid
(v_{z_1},P^2_\ell,v_{z_2})\in E\}.
\]
These constructions are inverse to each other up to renaming of the objects
(or, equivalently, graph nodes). Therefore the two representations contain
the same information and are isomorphic.
\hfill\(\square\)

\paragraph{Remark.}
This equivalence relies on the restriction to predicates of arity at most two:
unary predicates map naturally to node properties and binary predicates to
edges. Higher-arity predicates would require a generalized representation,
such as hypergraphs, and therefore no longer correspond
directly to an ordinary scene graph.

\end{document}